\documentclass[10pt]{article}
\usepackage[preprint]{tmlr}

\usepackage{amsmath,amssymb,amsthm}
\usepackage{array}
\usepackage{booktabs,multirow}
\usepackage{caption}
\usepackage{enumitem}
\usepackage{float}
\usepackage{graphicx}
\usepackage{microtype}
\usepackage{placeins}
\usepackage{hyperref}
\usepackage{url}

\newtheorem{definition}{Definition}

\newtheorem{proposition}{Proposition}
\newcommand{\cmark}{\checkmark}
\newcommand{\xmark}{$\times$}

\floatstyle{ruled}
\newfloat{algorithm}{tbp}{loa}
\floatname{algorithm}{Algorithm}

\title{Qu-LoRA: Discovering and Overcoming the Frozen-Adapter Bottleneck in LoRA-Based Continual Learning}
\author{\name Weiwei Ma \\
        \addr Institute for Informatics, Data Science and Biostatistics, Washington University School of Medicine in St. Louis, St. Louis, MO 63110 \\
        \name Jin Yang \\
        \addr Department of Radiation Oncology, Icahn School of Medicine at Mount Sinai, New York, NY 10029 \\
        \name Peijie Qiu \\
        \addr Mallinckrodt Institute of Radiology, Washington University School of Medicine in St. Louis, St. Louis, MO 63110 \\
        \name Zhaoqi An \\
        \addr Mallinckrodt Institute of Radiology, Washington University School of Medicine in St. Louis, St. Louis, MO 63110 \\
        \name Xiaofeng Liu \email xiaofeng.liu@yale.edu \\
        \addr Departments of Radiology and Biomedical Imaging, and Biomedical Informatics and Data Science, Yale University, New Haven, CT 06519}

\begin{document}

\maketitle

\begin{abstract}
Existing LoRA-based continual learning methods commonly preserve previous knowledge by assigning task-specific adapters and freezing them after each task. While effective for reducing forgetting, this design creates a \emph{frozen-adapter bottleneck}: earlier adapters cannot benefit from later related tasks, cross-task transfer is structurally blocked, and continual learning becomes adapter accumulation rather than cumulative improvement. We identify this bottleneck and propose Qu-LoRA, a quantum-inspired non-frozen LoRA continual learning framework. Qu-LoRA introduces three operational modules: \emph{Quantum Superposition Construction}, which combines adapter responses as amplitude-like states before probability formation; \emph{Quantum Entanglement Tuning}, which uses a classical task-coherence matrix to regulate phase relationships and gradient flow; and \emph{Quantum Inference}, which performs Born-rule-style squared-amplitude readout without requiring task identity. We emphasize that these terms are used as quantum-probability-inspired modeling analogies, not as claims of physical quantum computation. Across Split CIFAR-100, Split ImageNet-R, CUB-200, and VTAB, Qu-LoRA improves final average accuracy over strong prompt-, adapter-, and LoRA-based baselines while maintaining low forgetting. On Split CIFAR-100, Qu-LoRA reduces forgetting from 4.65\% to 1.17\% relative to the frozen-adapter variant.
\end{abstract}

\section{Introduction}

Continual learning (CL) aims to train models that acquire new skills over time while preserving previously learned knowledge~\citep{kirkpatrick2017overcoming,rebuffi2017icarl}. This problem becomes especially important for large-scale pre-trained models, which must adapt to evolving data distributions while retaining both the rich representations learned during pretraining and task-specific information acquired sequentially. Parameter-efficient fine-tuning (PEFT), particularly Low-Rank Adaptation (LoRA)~\citep{hu2022lora}, has become a widely used strategy for adapting such models, offering strong performance with minimal parameter cost.

\begin{figure}[!t]
    \centering
\includegraphics[width=0.92\linewidth]{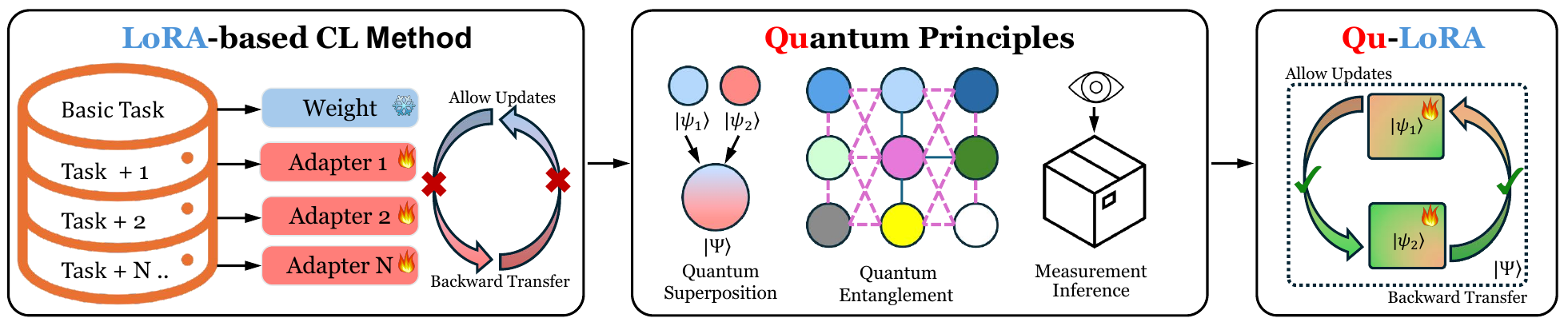}
\caption{Conceptual motivation and design of Qu-LoRA. \textbf{Left:} Standard LoRA-based continual learning adds task-specific adapters and typically freezes previous adapters, which preserves stability but blocks backward transfer. \textbf{Middle:} Qu-LoRA is inspired by three quantum-probability operations: superposition, entanglement, and measurement. \textbf{Right:} We instantiate these operations as three classical neural-network modules: Quantum Superposition Construction for amplitude-level adapter coexistence, Quantum Entanglement Tuning for task-coherence-controlled interaction, and Quantum Inference for Born-rule-style task-ID-free readout.}

\label{fig:1}
\end{figure}

Despite recent progress, applying PEFT to CL remains challenging. Existing LoRA-based continual learning approaches~\citep{zhou2024expandable,wang2022learning,wang2022dualprompt,wang2024hierarchical,smith2023coda,sprompt,SEMA,adamadapter,yu2025fm,yu2026ladderedit} often adopt a freezing strategy, in which previously learned task adapters remain immutable once training moves to a new task. 
As shown in Fig.~\ref{fig:1} (Left), freezing effectively prevents catastrophic forgetting but introduces a structural limitation that we call the \emph{frozen-adapter bottleneck}: earlier tasks remain locked into potentially suboptimal solutions, semantically related tasks cannot reinforce one another, and later tasks cannot improve earlier ones~\citep{liang2024inflora,wu2025s,yu2025fm,cllora,clora}.
Conversely, if adapters are allowed to update without control, gradients from new tasks overwrite earlier ones, leading to catastrophic interference~\citep{kirkpatrick2017overcoming,zenke2017continual,ma2026u,yu2026fgcarl,yu2025harnessing}. This creates a fundamental dilemma: freezing preserves stability but limits plasticity, whereas unrestricted updating preserves plasticity but causes catastrophic interference.
This dilemma motivates a key question, which we denote as \textbf{RQ1}: \textbf{\textit{Can we create a representation space in which multiple task adapters can coexist, interact selectively, and be retrieved without explicit task identity, while remaining trainable throughout continual learning?}}


At its core, \textbf{RQ1} is not merely an optimization challenge, but a modeling problem. 
Existing continual learning methods implicitly assume that tasks should be either strictly isolated to ensure stability or jointly optimized at the cost of interference. 
However, real-world tasks rarely conform to such binary assumptions. 
Tasks may partially overlap in semantics, share latent structures at different abstraction levels, or become relevant only under specific input conditions. 
This calls for a representation space in which tasks are neither fully separated nor fully merged but can \emph{coexist}, \emph{interact selectively}, and be \emph{retrieved dynamically} based on the input without relying on explicit task boundaries.
In this work, the key challenge is to design a principled mechanism that governs task coexistence, interaction, and selection within a shared parameter space, without relying on explicit task boundaries.

The requirements posed by \textbf{RQ1} naturally align with the operational structure of quantum probability: states can coexist in superposition, relative phases can induce constructive or destructive interference, and squared-amplitude measurement converts amplitudes into probabilities. In Qu-LoRA, we use these ideas as a modeling template rather than as a physical claim. Specifically, \emph{Quantum Superposition} denotes amplitude-level adapter coexistence, \emph{Quantum Entanglement} denotes task-coherence-controlled coupling between adapters, and \emph{Quantum Inference} denotes Born-rule-style squared-amplitude readout.

Qu-LoRA introduces three mechanisms: 
\textit{\textbf{\uppercase\expandafter{\romannumeral1})}} 
Superposition-based adapter representation, enabling multiple task adapters to coexist and interact at the amplitude level before probabilities are formed.
\textit{\textbf{\uppercase\expandafter{\romannumeral2})}} 
Entanglement-inspired coherence modeling, which quantifies task relationships using multi-order statistical similarity and regulates phase relationships and gradient sharing, enabling mutual benefit while preventing destructive interference.
\textit{\textbf{\uppercase\expandafter{\romannumeral3})}} 
Measurement-driven inference, where a Born-rule-style readout converts the input-conditioned superposed state into class probabilities without requiring task identity.
Together, these components address the freeze-forget trade-off and allow all adapter parameters to remain trainable while maintaining strong stability and enabling backward knowledge transfer.

In summary, our main contributions are as follows:
\begin{itemize}[noitemsep,nolistsep]
\item We identify the \emph{frozen-adapter bottleneck} in LoRA-based continual learning: freezing previous adapters preserves stability but structurally blocks backward transfer and cumulative improvement.
\item We propose Qu-LoRA, a quantum-inspired non-frozen LoRA framework that keeps previous adapters trainable while controlling cross-task interference.
\item We introduce three operational modules in Qu-LoRA: \emph{Quantum Superposition Construction}, which represents task adapters as Qu-States and combines their amplitude-like responses before probability formation, \emph{Quantum Entanglement Tuning}, which estimates task coherence from frozen-backbone statistics and regulates phase relationships and gradient flow between adapters, and \emph{Quantum Inference}, a Born-rule-style squared-amplitude readout that enables task-ID-free prediction without a separate task classifier.
\item We evaluate Qu-LoRA on Split CIFAR-100, Split ImageNet-R, CUB-200, and VTAB, showing improved final average accuracy and reduced forgetting compared with strong prompt-, adapter-, and LoRA-based continual learning baselines.
\end{itemize}

\begin{figure}[t!]
    \centering
\includegraphics[width=0.94\linewidth]{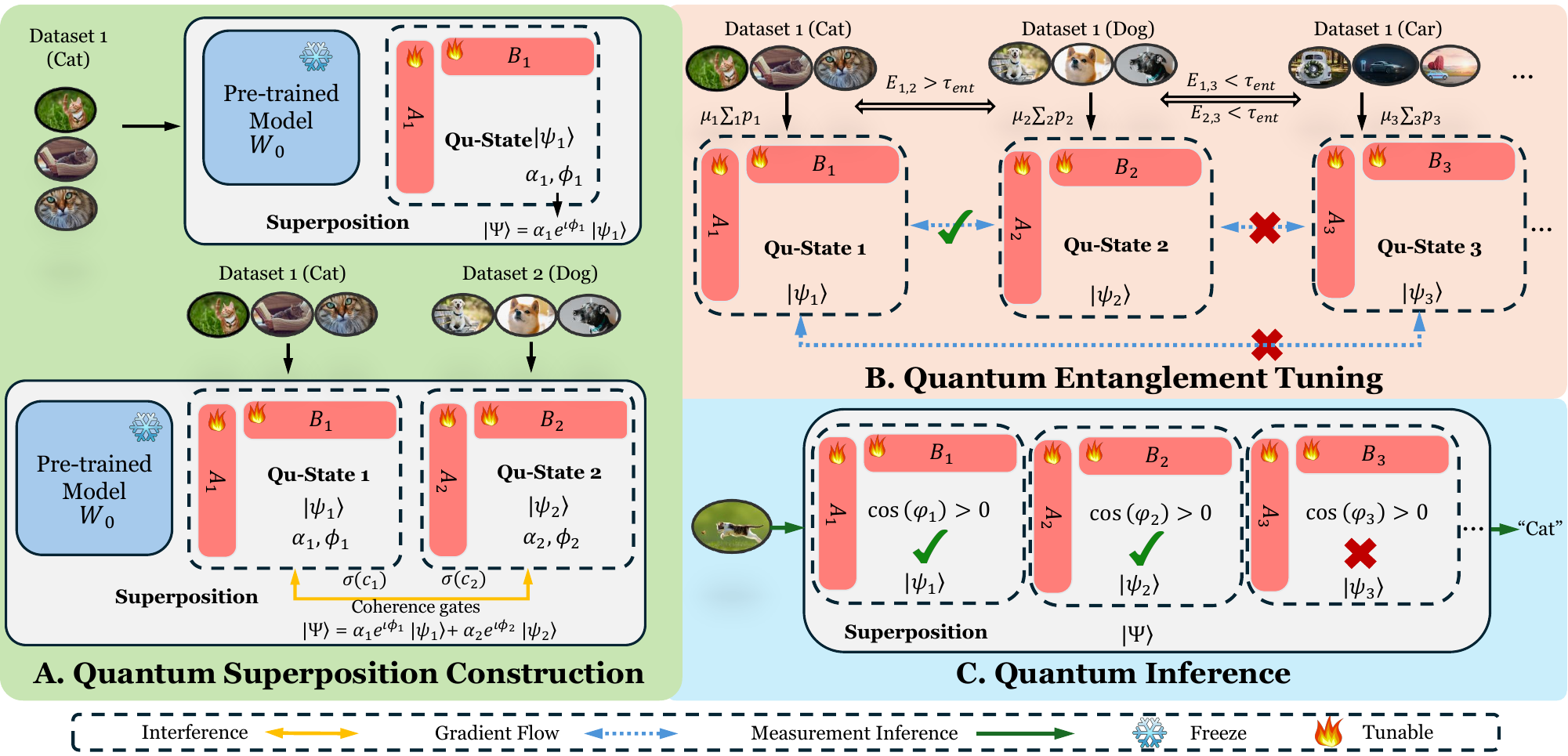}
\caption{Overview of Qu-LoRA. \textbf{(A) Quantum Superposition Construction} represents each task adapter as a Qu-State with an amplitude response, learnable magnitude, phase, and coherence gate, allowing multiple adapters to coexist before probability formation. \textbf{(B) Quantum Entanglement Tuning} estimates task relationships through a classical task-coherence matrix and uses it to regulate phase alignment and gradient flow between adapters (entanglement-inspired coupling, not physical entanglement). \textbf{(C) Quantum Inference} combines all Qu-States in an amplitude-like space and converts the resulting state into class probabilities through Born-rule-style squared-amplitude normalization, enabling task-ID-free prediction.}

\label{fig:framework}
\end{figure}

\section{Operational Quantum-Probability Modules for Continual Learning}
We use quantum-probability terminology as an \emph{operational template} for designing controlled adapter interaction in continual learning (CL), not as a claim of physical quantum computation.

\noindent \textbf{Superposition and multi-task memory.} \emph{Quantum Superposition} motivates combining adapter responses as amplitudes \emph{before} probability formation, which yields explicit cross-adapter interference terms that can be controlled by relative phases.

\noindent \textbf{Entanglement and task coupling.} \emph{Quantum Entanglement} motivates the idea that task components can exhibit structured dependence rather than independent behavior. In Qu-LoRA, we instantiate this only as a \emph{classical task-coherence matrix} estimated from frozen-backbone statistics, which then regulates phase alignment and cross-adapter gradient flow.

\noindent \textbf{Measurement and task-ID-free inference.} \emph{Quantum Inference} denotes a measurement-inspired readout that follows the Born-rule structure of squared-amplitude normalization. This readout is deterministic given the network outputs and does not imply physical wavefunction collapse.

Together, these three modules provide a practical way to keep previous task adapters trainable under \emph{controlled} cross-task updates, enabling backward transfer while maintaining stability.

\section{Methodology}

Qu-LoRA is designed to resolve the freeze-forget trade-off in LoRA-based continual learning. Existing PEFT-based continual learning methods often protect old tasks by freezing previous adapters. This preserves old-task performance, but it also prevents backward transfer: once an adapter is frozen, it cannot benefit from later related tasks. Qu-LoRA instead keeps all adapters trainable and controls their interaction through a quantum-probability mechanism.

The central idea is to treat each task adapter as a \emph{Qu-State}: an amplitude-bearing adapter response equipped with a learnable magnitude, phase, and coherence gate. Qu-LoRA is quantum-inspired rather than quantum-physical: we do not claim that LoRA parameters are physical wavefunctions or that training follows quantum dynamics.

Throughout the paper, we keep the terms \emph{Quantum Superposition}, \emph{Quantum Entanglement}, and \emph{Quantum Inference} to match the three modules in Fig.~\ref{fig:1} and Fig.~\ref{fig:framework}. These terms refer to operational mechanisms in a classical neural network: amplitude-level adapter superposition before probability formation, task-coherence-controlled coupling between adapters, and Born-rule-style squared-amplitude readout. They do not imply physical quantum processes.

\subsection{Quantum Superposition Construction: Qu-State Adapter Representation}
\label{sec:qu_state}

For a frozen pretrained weight matrix $W_0\in\mathbb{R}^{d\times k}$, task $i$ is assigned a LoRA update
\begin{equation}
\Delta W_i = A_i B_i,
\label{eq:lora_update}
\end{equation}
where $A_i\in\mathbb{R}^{d\times r}$, $B_i\in\mathbb{R}^{r\times k}$, and $r\ll \min(d,k)$. Given an input $x$, adapter $i$ produces logits $z_i(x)\in\mathbb{R}^{C_{\mathrm{cls}}}$. Instead of treating these logits as a completed prediction, Qu-LoRA first converts them into a class-amplitude vector:
\begin{equation}
a_i(x)=
\sqrt{\frac{\operatorname{softmax}(z_i(x)/\tau)+\epsilon}{1+C_{\mathrm{cls}}\epsilon}},
\label{eq:adapter_amplitude}
\end{equation}
where $\tau$ is a temperature, $C_{\mathrm{cls}}$ is the number of classes, and $\epsilon$ is a small numerical constant. This makes $a_i(x)$ a real-valued nonnegative amplitude-like vector whose squared entries approximately sum to one while avoiding numerical zeros. Each Qu-State is then represented as
\begin{equation}
\psi_i(x)=\alpha_i g_i e^{\mathrm{i}\phi_i}a_i(x),
\label{eq:qu_state}
\end{equation}
where $\alpha_i$ is a learnable magnitude, $\phi_i$ is a phase, $g_i=\sigma(c_i)$ is a coherence gate, and $\mathrm{i}=\sqrt{-1}$. The magnitudes satisfy
\begin{equation}
\sum_{i=1}^{t}\alpha_i^2=1,
\label{eq:born_normalization}
\end{equation}
so that $\alpha_i^2$ represents the prior participation strength of adapter $i$ in the coherent adapter bank.

After learning $t$ tasks, Qu-LoRA maintains the superposed adapter state
\begin{equation}
\Psi(x)=\sum_{i=1}^{t}\psi_i(x)
=
\sum_{i=1}^{t}\alpha_i g_i e^{\mathrm{i}\phi_i}a_i(x).
\label{eq:superposition}
\end{equation}
This is the operational meaning of \textbf{Quantum Superposition (QS)} in Qu-LoRA. It is not merely the existence of multiple adapters. It means that multiple adapters contribute amplitudes before probabilities are formed. Expanding the squared magnitude of Eq.~\eqref{eq:superposition} gives
\begin{equation}
|\Psi(x)|^2
=
\sum_{i=1}^{t}\alpha_i^2 g_i^2 
\big(a_i(x)\odot a_i(x)\big)
+
\sum_{i<j}
2\alpha_i\alpha_j g_i g_j
\cos(\phi_i-\phi_j)
\big(a_i(x)\odot a_j(x)\big).
\label{eq:interference_expansion}
\end{equation}
All products in Eq.~\eqref{eq:interference_expansion} are element-wise over the class dimension.
The interference term in Eq.~\eqref{eq:interference_expansion} is the central role of the quantum-inspired formulation. Classical adapter averaging combines already-normalized predictions with nonnegative weights and therefore can only interpolate among adapter outputs. Qu-LoRA instead combines adapter evidence in an amplitude space before probabilities are formed. The squared-magnitude readout then creates explicit cross-adapter terms controlled by relative phases. This enables related adapters to amplify shared evidence and conflicting adapters to suppress one another, providing a controlled interaction mechanism for non-frozen continual learning.
The second term is the interference term. When two adapters have aligned phases, their evidence is amplified. When their phases are opposed, their evidence is suppressed. This differs from classical adapter averaging in an important way, where all adapters contribute with nonnegative weights after prediction.

\subsection{Quantum Entanglement Tuning: Task Coherence and Gradient Flow}
\label{sec:entanglement_guided_gf}

Superposition allows adapters to coexist, but it does not decide which adapters should interact. Qu-LoRA therefore builds a task-adapter coherence structure. For each task, we store compact statistics from the frozen pretrained feature space: mean $\mu_i$, covariance $\Sigma_i$, and distribution estimate $p_i$. We first compute a multi-order preparation score:
\begin{equation}
E_{ij}
=
\frac{1}{3}
\left[
F(\mu_i,\mu_j)
+
S(\Sigma_i,\Sigma_j)
+
D_{\mathrm{sim}}(p_i,p_j)
\right],
\label{eq:entanglement_preparation}
\end{equation}
where $F$ measures first-order semantic alignment, $S$ measures second-order covariance alignment, and $D_{\mathrm{sim}}$ measures higher-order distributional similarity. Concretely, we use
\begin{equation}
F(\mu_i,\mu_j)=\frac{1+\cos(\mu_i,\mu_j)}{2},
\label{eq:first_order_sim}
\end{equation}
\begin{equation}
S(\Sigma_i,\Sigma_j)=\frac{1+\cos(\mathrm{vec}(\Sigma_i),\mathrm{vec}(\Sigma_j))}{2},
\label{eq:second_order_sim}
\end{equation}
and
\begin{equation}
D_{\mathrm{sim}}(p_i,p_j)=\exp\!\big(-D_{\mathrm{KL}}(p_i\,\|\,p_j)\big),
\label{eq:dist_sim}
\end{equation}
so that each term lies in $[0,1]$ and higher values indicate stronger coherence.

We emphasize that $E_{ij}$ itself is not physical entanglement. It is a classical preparation signal. The quantum-style object used by Qu-LoRA is the task-adapter coherence matrix:
\begin{equation}
C=\Pi_{\mathrm{PSD}}(E),
\label{eq:coherence_matrix}
\end{equation}
where $\Pi_{\mathrm{PSD}}$ projects $E$ to a normalized positive semi-definite matrix with $C_{ii}=1$ and $0\le C_{ij}\le 1$. The off-diagonal entries $C_{ij}$ determine which task adapters remain coherently coupled. High $C_{ij}$ keeps an interaction channel open; low $C_{ij}$ decoheres the task pair and suppresses harmful interaction. This is the operational meaning of \emph{entanglement-inspired task coupling} (Ent) in Qu-LoRA: $C$ is a classical coherence matrix that controls which adapter states are allowed to interact.

The coherence matrix controls both phase and gradient flow. Phase Dynamics (PD) assigns phases by minimizing
\begin{equation}
\mathcal{L}_{\mathrm{phase}}
=
\sum_{i<j}
\left[
\cos(\phi_i-\phi_j)
-
\cos\!\left(\pi(1-C_{ij})\right)
\right]^2.
\label{eq:phase_dynamics}
\end{equation}
When $C_{ij}\approx 1$, Eq.~\eqref{eq:phase_dynamics} encourages $\phi_i\approx\phi_j$, yielding constructive interference. When $C_{ij}\approx 0$, it discourages constructive alignment between the pair, reducing their coherent interaction. In multi-task sequences, this objective defines a global phase geometry that best satisfies all pairwise coherence constraints, rather than enforcing perfect pairwise opposition for every unrelated pair.

During training on task $t$, previous adapters are not frozen. However, an old adapter $i<t$ receives gradients only through its coherent channel with the current task:
\begin{equation}
\nabla_{\theta_i}\mathcal{L}_{\mathrm{task}}
\leftarrow
\rho C_{it}\nabla_{\theta_i}\mathcal{L}_{\mathrm{task}},
\quad i<t,
\label{eq:coherent_gradient_flow}
\end{equation}
where $\rho\in[0,1]$ controls the global strength of backward transfer. When $\rho=0$, Qu-LoRA reduces to a frozen-adapter method. When $\rho$ is too large, unrelated adapters may drift together and forgetting increases. An intermediate value opens coherent channels for related tasks while suppressing decohered channels, explaining the stability--plasticity behavior observed in Fig.~4.

\paragraph{What is (and is not) scaled.} Eq.~\eqref{eq:coherent_gradient_flow} scales only the task-supervised gradient flowing into \emph{previous} adapter parameters $\theta_i$ for $i<t$. The current-task adapter $\theta_t$ is updated normally. Gradients from state-survival regularization (e.g., $\mathcal{L}_{\mathrm{Zeno}}$) are not suppressed, since they explicitly preserve old task behavior. The coherence matrix $C$ is computed from frozen-backbone statistics and treated as a stop-gradient signal during training.

\subsection{Quantum Inference: State Survival and Born-Rule-Style Readout}
\label{sec:measurement_inference}

Because old adapters remain trainable, Qu-LoRA needs a protection mechanism that preserves old task states without freezing parameters. After task $i$ is learned, we store a compact reference distribution $q_i$ over classes computed on a small, non-sensitive summary representation (e.g., class-level prototypes or feature/statistics-based representatives rather than raw training examples). During later training, the current adapter bank induces an updated distribution $\tilde q_i$ on the same summary inputs. We measure old-task survival using fidelity:
\begin{equation}
s_i
=
\left(
\sum_{c=1}^{C}
\sqrt{q_i(c)\tilde{q}_i(c)+\epsilon}
\right)^2.
\label{eq:state_survival}
\end{equation}
The Zeno-style state protection loss is
\begin{equation}
\mathcal{L}_{\mathrm{Zeno}}
=
\sum_{i<t}g_i(1-s_i).
\label{eq:zeno_loss}
\end{equation}
This is the operational meaning of \textbf{LZeno}. It protects old task states, not raw parameter positions. An old adapter may move if its task state remains observable or improves through coherent transfer. An update is suppressed only when it causes a transition out of the protected old-task subspace.

At inference time, Qu-LoRA performs measurement-driven readout. The input $x$ defines the measurement context because it determines each adapter amplitude $a_i(x)$. The coherent state before readout is $\Psi(x)$ from Eq.~\eqref{eq:superposition}. The class probability is obtained by a Born-rule-style measurement:
\begin{equation}
p(y=c\mid x)
=
\frac{|\Psi_c(x)|^2}
{\sum_{k=1}^{C}|\Psi_k(x)|^2}.
\label{eq:measurement_readout}
\end{equation}
The predicted class is
\begin{equation}
\hat{y}
=
\arg\max_{c}p(y=c\mid x).
\label{eq:prediction}
\end{equation}
This is the operational meaning of our \emph{measurement-inspired readout}. It follows the Born-rule structure of squared-amplitude normalization, but it is a deterministic neural-network readout rather than physical wavefunction collapse or stochastic task switching. Before readout, all learned adapter amplitudes coexist; after readout, the model emits one observable class prediction.

Together, QS, Ent, GF, PD, LZeno, and born-rule readout allow all adapters to remain trainable while maintaining stability and enabling backward knowledge transfer. We demonstrate the entire workflow of Qu-LoRA in Algorithm~\ref{alg:qulora}.

\begin{algorithm}[!htbp]
\caption{Qu-LoRA training and task-ID-free inference}
\label{alg:qulora}
\textbf{Require:} Frozen pretrained model \(f_0\), task sequence \(\{\mathcal{D}_t\}_{t=1}^T\), LoRA rank \(r\)\\
\textbf{Ensure:} Adapter bank \(\mathcal{A}\), reference-state bank \(\mathcal{R}\)

\begin{enumerate}[label=\arabic*:, leftmargin=2em, nosep]
\item Initialize adapter bank \(\mathcal{A}\leftarrow\emptyset\), reference bank \(\mathcal{R}\leftarrow\emptyset\)
\item \textbf{for} \(t=1,\ldots,T\) \textbf{do}
\item \hspace*{1em}Add a new LoRA adapter \(\Delta W_t=A_tB_t\) as a Qu-State to \(\mathcal{A}\)
\item \hspace*{1em}Extract frozen-backbone task statistics \((\mu_t,\Sigma_t,p_t)\)
\item \hspace*{1em}Compute preparation scores \(E_{it}\) using Eq.~\eqref{eq:entanglement_preparation}
\item \hspace*{1em}Update coherence matrix \(C=\Pi_{\mathrm{PSD}}(E)\) using Eq.~\eqref{eq:coherence_matrix}
\item \hspace*{1em}Update phases \(\{\phi_i\}_{i=1}^{t}\) using Eq.~\eqref{eq:phase_dynamics}
\item \hspace*{1em}\textbf{for all} minibatches \((x,y)\in\mathcal{D}_t\) \textbf{do}
\item \hspace*{2em}Compute adapter amplitudes \(\{a_i(x)\}_{i=1}^{t}\) using Eq.~\eqref{eq:adapter_amplitude}
\item \hspace*{2em}Form coherent state \(\Psi(x)\) using Eq.~\eqref{eq:superposition}
\item \hspace*{2em}Obtain prediction \(p(y\mid x)\) using Eq.~\eqref{eq:measurement_readout}
\item \hspace*{2em}Compute supervised loss \(\mathcal{L}_{\mathrm{task}}\), phase loss \(\mathcal{L}_{\mathrm{phase}}\), and state-survival loss \(\mathcal{L}_{\mathrm{Zeno}}\)
\item \hspace*{2em}Scale old-adapter supervised gradients:
\\\hspace*{3.5em}
\(\nabla_{\theta_i}\mathcal{L}_{\mathrm{task}}
\leftarrow \rho C_{it}\nabla_{\theta_i}\mathcal{L}_{\mathrm{task}}\), for \(i<t\)
\item \hspace*{2em}Update adapters, amplitudes, phases, and gates using the combined training objective
\item \hspace*{1em}\textbf{end for}
\item \hspace*{1em}Store reference output distribution \(q_t\) in \(\mathcal{R}\)
\item \textbf{end for}
\end{enumerate}
\textbf{Inference:} for a test input \(x\), compute \(\Psi(x)\) over all adapters in \(\mathcal{A}\) and output \(\hat{y}\) using Eq.~\eqref{eq:prediction}
\end{algorithm}

\section{Experiments}

We train and evaluate Qu-LoRA on multiple challenging CL benchmarks following the class-incremental setting: Split CIFAR-100 (100 classes), Split ImageNet-R (200 classes of artistic renditions), CUB-200 (200 fine-grained bird categories), and VTAB (50 classes) to test multi-domain CL. See \textbf{Appendix} for detailed dataset and task configurations.

\begin{table}
  \centering
  \caption{Overall performance comparison on Split CIFAR-100 and Split ImageNet-R in 10 incremental tasks. We present Final Average Accuracy (FA\%), Cumulative Average Accuracy (CA\%), and Average Forgetting Measure (FM\%) of all methods under different CL methods on the same pre-trained model ({\bf ViT-B/16-IN21K}).}
\label{tab:cifar_imagenet}
\small
\setlength{\tabcolsep}{2pt}
\begin{tabular*}{\linewidth}{@{\extracolsep{\fill}}>{\raggedright\arraybackslash}p{128pt}rrrrrr@{}}
\toprule
\multirow{2}{*}{Method} & \multicolumn{3}{c}{Split CIFAR-100} & \multicolumn{3}{c}{Split ImageNet-R} \\ \cmidrule(lr){2-4} \cmidrule(lr){5-7}
                        & \multicolumn{1}{c}{\textbf{FA} ($\uparrow$)} & \multicolumn{1}{c}{\textbf{CA}($\uparrow$)} & \multicolumn{1}{c}{\textbf{FM}($\downarrow$)} & \multicolumn{1}{c}{\textbf{FA} ($\uparrow$)} & \multicolumn{1}{c}{\textbf{CA}($\uparrow$)} & \multicolumn{1}{c}{\textbf{FM}($\downarrow$)} \\ \midrule
Fine-tune & $34.17 \pm 7.55$ & $37.51 \pm 8.20$ & $58.37 \pm 9.63$ & $31.71 \pm 6.77$ & $36.69 \pm 8.37$ & $60.51 \pm 13.51$ \\
\midrule
\multicolumn{7}{@{}l}{\emph{Regularization}} \\
EWC~\citep{kirkpatrick2017overcoming}         & $86.01 \pm 1.86$ & $89.42 \pm 1.71$ & $4.57 \pm 0.56$ & $70.31 \pm 1.17$ & $75.80 \pm 0.52$ & $5.72 \pm 1.40$ \\
SI~\citep{zenke2017continual}    & $86.51 \pm 0.61$ & $90.15 \pm 0.52$ & $4.54 \pm 0.15$ & $69.58 \pm 0.54$ & $74.17 \pm 1.41$ & $6.07 \pm 0.72$ \\
\midrule
\multicolumn{7}{@{}l}{\emph{Prompt-based}} \\
L2P~\citep{wang2022learning}        & $80.71 \pm 1.47$ & $86.61 \pm 0.91$ & $6.29 \pm 1.17$ & $65.61 \pm 0.75$ & $69.28 \pm 0.81$ & $8.27 \pm 1.72$ \\
DualPrompt~\citep{wang2022dualprompt}  & $85.51 \pm 0.48$ & $88.59 \pm 0.81$ & $4.37 \pm 0.55$ & $67.47 \pm 0.41$ & $72.98 \pm 0.71$ & $6.56 \pm 0.34$ \\
S-Prompt~\citep{sprompt}    & $86.02 \pm 0.76$ & $88.97 \pm 0.69$ & $3.41 \pm 0.53$ & $68.17 \pm 0.37$ & $73.21 \pm 0.59$ & $6.17 \pm 0.38$ \\
CODA-Prompt~\citep{smith2023coda} & $86.13 \pm 0.53$ & $89.62 \pm 1.07$ & $4.59 \pm 0.26$ & $69.28 \pm 0.51$ & $73.13 \pm 0.35$ & $5.31 \pm 0.45$ \\
HiDe-Prompt~\citep{wang2024hierarchical} & $89.55 \pm 0.28$ & $91.61 \pm 0.21$ & $2.01 \pm 0.28$ & $72.31 \pm 0.21$ & $74.17 \pm 0.15$ & $ 5.36 \pm 0.27$ \\
\midrule
\multicolumn{7}{@{}l}{\emph{Adapter-based}} \\
Fine-tune Adapter~\citep{adapter}         & $39.51 \pm 4.25$ & $45.72 \pm 3.05$ & $57.59 \pm 6.55$ & $31.54 \pm 6.39$ & $38.52 \pm 5.47$ & $50.12 \pm 7.45$ \\
ADAM + Adapter~\citep{adamadapter} & $86.12 \pm 0.35$ & $87.72 \pm 0.29$ & $3.59 \pm 0.51$ & $71.22 \pm 0.81$ & $75.26 \pm 0.39$ & $6.61 \pm 0.38$ \\
SEMA~\citep{SEMA} & $85.17 \pm 0.35$ & $88.25 \pm 0.44$ & $2.46 \pm 0.51$ & $78.56 \pm 0.33$ & $79.95 \pm 0.48$ & $6.77 \pm 0.58$ \\
EASE~\citep{zhou2024expandable} & $88.32 \pm 0.51$ & $92.16 \pm 0.21$ & $1.94 \pm 0.27$ & $75.26 \pm 1.01$ & $78.57 \pm 0.45$ & $4.98 \pm 0.81$ \\ 
\midrule
\multicolumn{7}{@{}l}{\emph{LoRA-based}} \\
InfLoRA~\citep{liang2024inflora}    & $82.17 \pm 0.49$ & $86.88 \pm 0.72$ & $3.56 \pm 0.36$ & $72.44 \pm 0.74$ & $73.60 \pm 0.83$ & $7.15 \pm 0.72$ \\
SD-LoRA~\citep{wu2025s} & $87.16 \pm 1.92$ & $89.94 \pm 0.69$ & $1.69 \pm 1.98$ & $77.48 \pm 0.68$ & $79.73 \pm 1.07$ & $5.36 \pm 0.67$ \\

C-LoRA~\citep{clora} & $87.05 \pm 0.85$ & $89.32 \pm 0.41$ & $2.82 \pm 0.95$ & $74.50 \pm 0.45$ & $76.80 \pm 1.01$ & $4.65 \pm 0.72$ \\

CL-LoRA~\citep{cllora} & $87.31 \pm 0.18$ & $90.22 \pm 0.16$ & $1.96 \pm 0.13$ & $75.84 \pm 0.29$ & $77.84 \pm 0.96$ & $5.96 \pm 0.78$ \\
\textbf{Ours} & $\textbf{91.17} \pm 0.09$ & $\textbf{93.00} \pm 0.31$ & $\textbf{1.17} \pm 0.24$ & $\textbf{79.87} \pm 0.27$ & $\textbf{81.95} \pm 0.46$ & $\textbf{3.10} \pm 0.39$ \\ 
\bottomrule
\end{tabular*}
\end{table}

As detailed in Tab.~\ref{tab:cifar_imagenet}, we systematically compared Qu-LoRA with representative methods from four CL paradigms based on regularization, prompt, adapter, and LoRA, respectively. All methods use the same ViT-B/16 backbone with ImageNet-21K pre-training~\citep{dosovitskiy2020image}. See \textbf{Appendix} for implementation and method details. 


Following standard CL protocols, we adopt three metrics. Final Average Accuracy (FA) measures performance across all tasks after training. Cumulative Average Accuracy (CA) tracks performance via a running average over the learning sequence. Average Forgetting Measure (FM) quantifies degradation on previous tasks. We prioritize FA and CA as they capture final performance and learning dynamics.

\begin{figure}[t!]
    \centering
\includegraphics[width=1\linewidth]{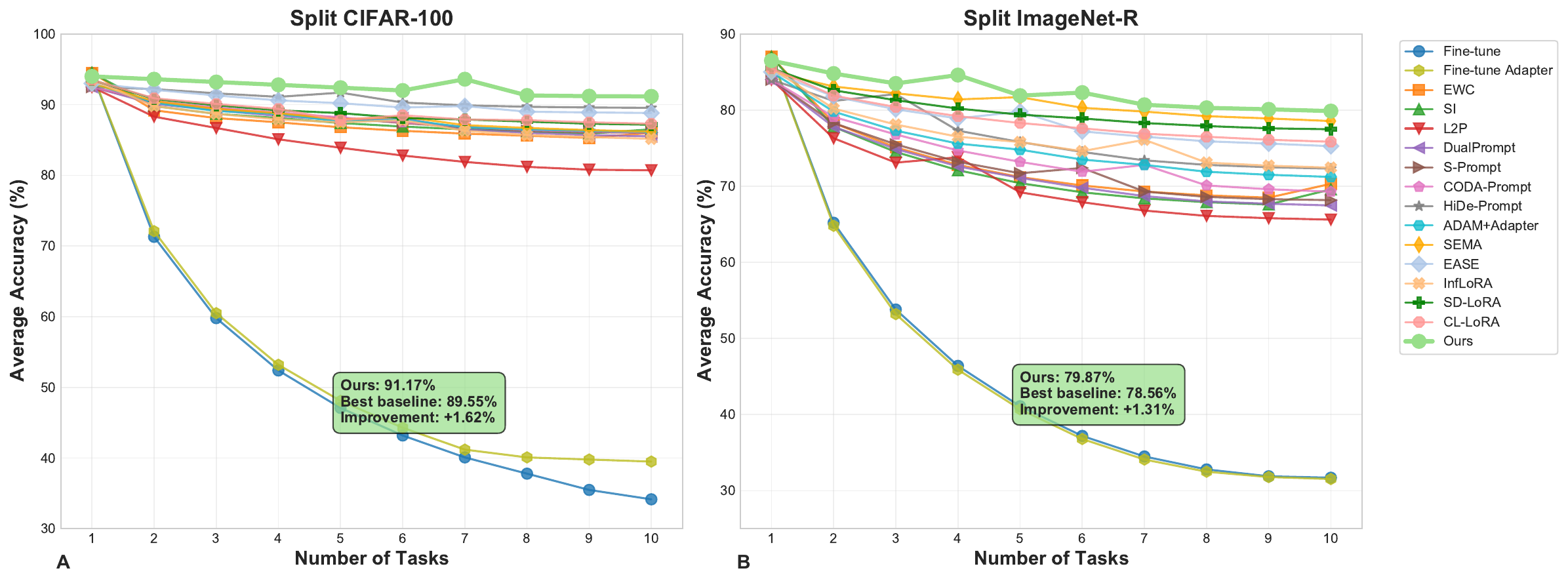}
    \caption{Average accuracy evolution during CL on Split CIFAR-100 \textbf{(A)} and Split ImageNet-R \textbf{(B)} for 10 tasks. Qu-LoRA maintains the highest performance throughout tasks.}
     
\label{fig:imag_performance}
\end{figure}

\textbf{Performance on Benchmark Datasets.}
In Tab.~\ref{tab:cifar_imagenet}, Qu-LoRA achieves 91.17\% FA with 1.17\% FM on Split CIFAR-100, outperforming the strongest prompt- and LoRA-based baselines. On Split ImageNet-R, Qu-LoRA reaches 79.87\% FA with 3.10\% FM, improving final accuracy over SEMA and all LoRA-based baselines. These results show that controlled adapter interaction improves final performance while maintaining low forgetting. In Fig.~\ref{fig:imag_performance}, Qu-LoRA maintains the highest accuracy trajectory across the sequence and shows a smaller degradation slope than most baselines as tasks accumulate.

\textbf{Scalability Analysis.} 
In Tab.~\ref{tab:benchmark-typicalmethods}, we demonstrate superior scalability for both short and long task sequences. On VTAB (5 tasks), Qu-LoRA achieves 94.25\% FA, outperforming all baselines including CL-LoRA (87.81\%). On the more challenging CUB-200 with 20 tasks, Qu-LoRA maintains 89.67\% FA while baselines range from 78.18\% to 87.33\%. Notably, Qu-LoRA does not freeze any adapters.

\begin{table}[t]
	\caption{Comparison to Adapter- and LoRA-based CL methods for the same pre-trained model ({\bf ViT-B/16-IN21K}) on other datasets with different amounts of tasks. Our Qu-LoRA does not freeze any LoRA adapters.}  
	\label{tab:benchmark-typicalmethods}
	\centering
	\resizebox{0.9\linewidth}{!}{%
		\begin{tabular}{@{}lccccccccc }
			\toprule
			\multicolumn{1}{l}{\multirow{2}{*}{Method}} &
			\multicolumn{1}{l}{\multirow{2}{*}{Freeze Adapter}} & 
			\multicolumn{2}{c}{VTAB (5 tasks)} & \multicolumn{2}{c}{CUB200 (20 tasks)} &   \\
			& & {FA($\uparrow$)} & {FM($\downarrow$)} 
			& {FA($\uparrow$)} & {FM($\downarrow$)} 
			\\
			\midrule
            EASE &\cmark &$91.25\pm 0.11$& $2.62\pm 0.59$ & $80.08\pm 3.25$& $6.42\pm 2.47$\\
            SEMA &\cmark &$89.15\pm 0.29$& $3.17\pm 0.59$ & $78.18\pm 2.65$& $7.37\pm 3.71$\\
			InfLoRA& \cmark & $86.51\pm 0.47$&$3.25\pm 1.95$ &$85.44\pm 2.07$&$6.47\pm 1.33$ \\
			SD-LoRA &\cmark  & $88.12\pm 0.23$&$1.78\pm 0.16$ &$87.33\pm 1.69$&$3.58\pm 0.51$\\
			C-LoRA  &\cmark   & $87.77\pm 0.61$&$1.51\pm 0.38$ &$85.51\pm 2.28$&$3.87\pm 1.89$\\
			 CL-LoRA &\cmark &$87.81\pm 0.39$&$1.27\pm 0.31$ &$86.16\pm 1.85$&$4.87\pm 1.89$\\
			\midrule
			\textbf{Ours}  &\xmark & $\textbf{94.25}\pm 0.09$& \ $\textbf{1.02}\pm 0.03$  & \ $\textbf{89.67}\pm 0.33$ &  $\textbf{3.12}\pm 1.01$\\
			\bottomrule
		\end{tabular}
	}
	
\end{table}

\begin{table}[t]
	\caption{Inference method comparison. We evaluate different inference strategies with and without task identity on Split CIFAR-100 and ImageNet-R (10 tasks).}
	\label{tab:inference-comparison}
	\centering
	\resizebox{0.9\linewidth}{!}{%
		\begin{tabular}{@{}lccccc}
			\toprule
			\multicolumn{1}{l}{\multirow{2}{*}{Method}} &
			\multicolumn{1}{c}{\multirow{2}{*}{Task ID Required}} & 
			\multicolumn{2}{c}{Split CIFAR-100} & \multicolumn{2}{c}{ImageNet-R} \\
			\cmidrule(lr){3-4} \cmidrule(lr){5-6}
			& & FA($\uparrow$) & Gap & FA($\uparrow$) & Gap \\
			\midrule
			Oracle & Yes & 94.36 & -- & 85.53 & -- \\
			\textbf{Quantum Superposition Inference} & \textbf{No} & \textbf{91.17} & \textbf{-3.19} & \textbf{79.87} & \textbf{-5.66} \\
			Task Prediction + Switch & Predicted & 88.92 & -5.44 & 76.92 & -8.61 \\
			Simple Average & No & 84.35 & -10.01 & 73.35 & -12.18 \\
			\bottomrule
		\end{tabular}
	}
	
\end{table}

\begin{table}[!t]
	\caption{Ablation study of Qu-LoRA's Gradient Flow (GF), Entanglement (Ent), Quantum Superposition (QS), and Phase Dynamics (PD), on ImageNet-R for different numbers of tasks.}
	\label{tab:ablation-components}
	\centering
	\resizebox{0.8\linewidth}{!}{%
		\begin{tabular}{@{}cccccccccccc}
			\toprule
			\multicolumn{4}{c}{Components} & \multicolumn{2}{c}{5 Tasks} & \multicolumn{2}{c}{10 Tasks} & \multicolumn{2}{c}{20 Tasks} & \multicolumn{2}{c}{40 Tasks} \\
			\cmidrule(lr){1-4} \cmidrule(lr){5-6} \cmidrule(lr){7-8} \cmidrule(lr){9-10} \cmidrule(lr){11-12}
			GF & Ent & QS & PD & FA($\uparrow$) & Gain & FA($\uparrow$) & Gain & FA($\uparrow$) & Gain & FA($\uparrow$) & Gain \\
			\midrule
			\xmark & \xmark & \xmark & \xmark & 80.45 & -- & 75.23 & -- & 69.82 & -- & 62.15 & -- \\
			\cmark & \xmark & \xmark & \xmark & 81.72 & +1.27 & 76.94 & +1.71 & 72.34 & +2.52 & 65.92 & +3.77 \\
			\xmark & \cmark & \xmark & \xmark & 81.15 & +0.70 & 76.18 & +0.95 & 71.17 & +1.35 & 64.23 & +2.08 \\
			\xmark & \xmark & \cmark & \xmark & 80.78 & +0.33 & 75.67 & +0.44 & 70.45 & +0.63 & 62.98 & +0.83 \\
			\xmark & \xmark & \xmark & \cmark & 80.61 & +0.16 & 75.45 & +0.22 & 70.18 & +0.36 & 62.72 & +0.57 \\
			\cmark & \cmark & \xmark & \xmark & 82.95 & +2.50 & 78.78 & +3.55 & 75.08 & +5.26 & 69.84 & +7.69 \\
			\cmark & \cmark & \cmark & \xmark & 83.73 & +3.28 & 79.35 & +4.12 & 77.45 & +7.63 & 72.42 & +10.27 \\
			\midrule
			\cmark & \cmark & \cmark & \cmark & \textbf{84.25} & \textbf{+3.80} & \textbf{79.87} & \textbf{+4.64} & \textbf{78.92} & \textbf{+9.10} & \textbf{75.15} & \textbf{+13.00} \\
			\bottomrule
		\end{tabular}
	}
	
\end{table}

\begin{table}[!ht]
\caption{Ablation studies on ImageNet-R. Left: FA under different task-coherence metrics (10/20 tasks). Right: regularization components (10-task setting).}
\label{tab:ablation_combined}
\centering

\begin{minipage}[t]{0.45\linewidth}
    \centering
    \resizebox{\linewidth}{!}{%
        \begin{tabular}{@{}lcc}
            \toprule
            \multicolumn{1}{l}{Task-Coherence Metric} & 
            \multicolumn{1}{c}{10 Tasks} & \multicolumn{1}{c}{20 Tasks} \\
            \midrule
            No Coherence & 75.23 & 69.82 \\
            Mean Similarity Only & 77.45 & 73.82 \\
            Covariance Similarity Only & 76.92 & 72.95 \\
            Distribution Similarity Only & 76.38 & 72.18 \\
            Mean + Covariance & 78.21 & 75.36 \\
            \textbf{All} & \textbf{79.87} & \textbf{78.92} \\
            \bottomrule
        \end{tabular}
    }
\end{minipage}%
\hfill 
\begin{minipage}[t]{0.45\linewidth}
    \centering
    \resizebox{\linewidth}{!}{%
        \begin{tabular}{@{}lcc}
            \toprule
            \multicolumn{1}{l}{Regularization Configuration} & 
            \multicolumn{1}{c}{FA($\uparrow$)} & \multicolumn{1}{c}{FM($\downarrow$)} \\
            \midrule
            No Regularization & 73.85 & 8.12 \\
            Zeno Survival Only & 77.52 & 2.85 \\
            Phase Alignment Only & 77.93 & 2.38 \\
            Coherence Gate Only & 76.37 & 3.64 \\
            Gradient Bound Only & 76.05 & 3.98 \\
            \textbf{All Regularization} & \textbf{79.87} & \textbf{3.10} \\
            \bottomrule
        \end{tabular}
    }
\end{minipage}

\end{table}

\begin{figure}[!t]
    \centering
    \includegraphics[width=0.94\linewidth]{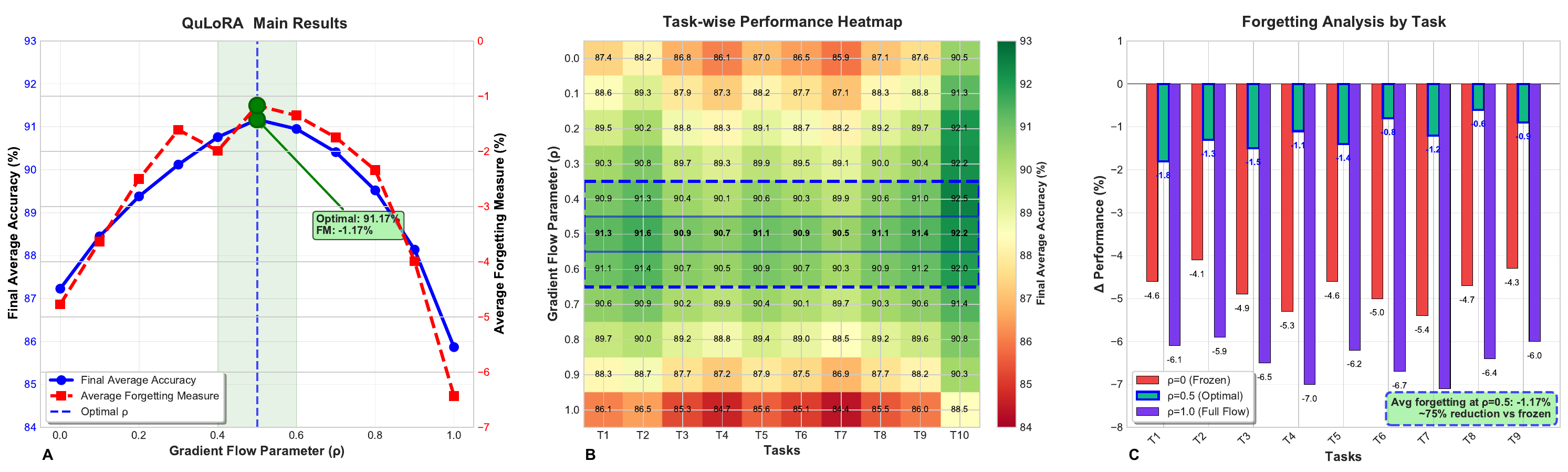}
    \caption{Qu-LoRA analysis on Split CIFAR-100. \textbf{(A)} Effect of gradient-flow strength $\rho$ on final average accuracy and forgetting. \textbf{(B)} Final per-task accuracy heatmap under different $\rho$. \textbf{(C)} Per-task signed forgetting gap under frozen, controlled-flow, and full-flow variants.
Negative values denote accuracy drops relative to the best previous performance.}
    
    \label{fig:gradient}
\end{figure}







\textbf{Ablation Studies.} We conduct systematic ablation studies to validate Qu-LoRA's design and its practical implications.

\noindent$\bullet${\textbf{Component Analysis:}} As shown in Tab.~\ref{tab:ablation-components}, from a baseline of 80.45\% FA (5 tasks), gradient flow adds +1.27\%, entanglement +0.70\%, quantum superposition +0.33\%, and phase dynamics +0.16\%. Crucially, the full system reaches 84.25\% (+3.80\%), exceeding the sum of individual gains (+2.46\%). This non-additive improvement suggests the components are complementary. Coherence-guided gradient flow is most effective when paired with amplitude-level interaction and phase control.

\noindent$\bullet$\textbf{Gradient Flow Analysis.} Fig.~\ref{fig:gradient}.A shows optimal gradient flow at $\rho=0.5$, achieving 91.17\% accuracy with 1.17\% forgetting on CIFAR-100 (vs. 4.65\% for frozen adapters). Fig.~\ref{fig:gradient}.B indicates more uniform task-wise performance under controlled gradient flow, supporting the stability--plasticity trade-off enabled by coherent coupling. We also observe that overly large $\rho$ degrades older tasks, which is consistent with the role of $C_{it}$ as a coupling limiter rather than an unrestricted update path.

\noindent$\bullet$\textbf{Task-Coherence Metric Validation.}
In Tab.~\ref{tab:ablation_combined}, our multi-order coherence metric improves ImageNet-R accuracy over single statistics. The complete metric reaches 79.87\% at 10 tasks versus 75.23\% without coherence, indicating that mean, covariance, and distributional alignment capture complementary aspects of task relatedness. The gain increases at 20 tasks, suggesting that richer coupling signals become more important as task sequences lengthen.

\noindent$\bullet$\textbf{Regularization Effectiveness.} As in Tab.~\ref{tab:ablation_combined}, the regularizers are complementary. \(\mathcal{L}_{\mathrm{phase}}\) stabilizes the phase geometry induced by the task-coherence matrix, while \(\mathcal{L}_{\mathrm{Zeno}}\) preserves old-task output behavior under later updates. Notably, using either term alone leaves a clear gap to the full regularization setting, indicating that structure preservation and state survival address different failure modes. In practice, this separation of roles helps maintain stability even when backward transfer is enabled.

\noindent$\bullet$\textbf{Inference Without Task Identity.} In Tab.~\ref{tab:inference-comparison}, Qu-LoRA reaches 91.17\% on CIFAR-100 without task labels (3.19\% below the oracle), reducing reliance on an explicit task classifier. The same readout also avoids discrete adapter selection, so related adapters can jointly contribute when their evidence is consistent. This behavior is consistent with our amplitude-level combination, where interference can amplify shared evidence rather than forcing a hard routing decision.

\noindent$\bullet$\textbf{Computational Overhead.} Backward transfer adds modest cost. Training compute increases from 35.12 to 38.20 GFLOPs (+8.8\%), and parameters per task increase from 0.37M to 0.59M due to magnitude, phase, and gate variables. These costs are dominated by maintaining an active adapter bank rather than by complex arithmetic, and they remain small in the 10 to 40 task regimes evaluated here. We report more details in \textbf{Appendix}.


\section{Conclusion}

We presented Qu-LoRA, a quantum-inspired LoRA-based continual learning framework that keeps previously learned adapters trainable under controlled cross-task interaction. Qu-LoRA instantiates three operational modules---\emph{Quantum Superposition Construction} (amplitude-level adapter superposition before probability formation), \emph{Quantum Entanglement Tuning} (classical task-coherence-controlled coupling), and \emph{Quantum Inference} (Born-rule-style squared-amplitude readout)---to mitigate the frozen-adapter bottleneck and enable backward transfer while maintaining stability. Empirically, Qu-LoRA reduces forgetting on Split CIFAR-100 from 4.65\% to 1.17\% relative to the frozen-adapter variant, and improves final average accuracy across multiple benchmarks without requiring task identity at inference. These results suggest that keeping prior adapters trainable can be practical when cross-task updates are coherence bounded. 
These findings suggest that controlled interaction, rather than strict freezing, is a viable design principle for LoRA-based continual learning.


\FloatBarrier
\bibliography{references}

@inproceedings{rebuffi2017icarl,
  title={icarl: Incremental classifier and representation learning},
  author={Rebuffi, Sylvestre-Alvise and Kolesnikov, Alexander and Sperl, Georg and Lampert, Christoph H},
  booktitle={CVPR},
  pages={2001--2010},
  year={2017}
}

@article{kirkpatrick2017overcoming,
  title={Overcoming catastrophic forgetting in neural networks},
  author={Kirkpatrick, James and Pascanu, Razvan and Rabinowitz, Neil and Veness, Joel and Desjardins, Guillaume and Rusu, Andrei A and Milan, Kieran and Quan, John and Ramalho, Tiago and Grabska-Barwinska, Agnieszka and others},
  journal={Proceedings of the national academy of sciences},
  volume={114},
  number={13},
  pages={3521--3526},
  year={2017},
  publisher={National Academy of Sciences}
}

@inproceedings{zhou2024expandable,
  title={Expandable subspace ensemble for pre-trained model-based class-incremental learning},
  author={Zhou, Da-Wei and Sun, Hai-Long and Ye, Han-Jia and Zhan, De-Chuan},
  booktitle={CVPR},
  pages={23554--23564},
  year={2024}
}

@inproceedings{zenke2017continual,
  title={Continual learning through synaptic intelligence},
  author={Zenke, Friedemann and Poole, Ben and Ganguli, Surya},
  booktitle={ICML},
  pages={3987--3995},
  year={2017},
  organization={PMLR}
}

@article{wu2025s,
  title={SD-LoRA: Scalable Decoupled Low-Rank Adaptation for Class Incremental Learning},
  author={Wu, Yichen and Piao, Hongming and Huang, Long-Kai and Wang, Renzhen and Li, Wanhua and Pfister, Hanspeter and Meng, Deyu and Ma, Kede and Wei, Ying},
  journal={ICLR},
  year={2025}
}

@inproceedings{liang2024inflora,
  title={Inflora: Interference-free low-rank adaptation for continual learning},
  author={Liang, Yan-Shuo and Li, Wu-Jun},
  booktitle={CVPR},
  pages={23638--23647},
  year={2024}
}

@inproceedings{wang2022learning,
  title={Learning to prompt for continual learning},
  author={Wang, Zifeng and Zhang, Zizhao and Lee, Chen-Yu and Zhang, Han and Sun, Ruoxi and Ren, Xiaoqi and Su, Guolong and Perot, Vincent and Dy, Jennifer and Pfister, Tomas},
  booktitle={CVPR},
  pages={139--149},
  year={2022}
}

@inproceedings{wang2022dualprompt,
  title={Dualprompt: Complementary prompting for rehearsal-free continual learning},
  author={Wang, Zifeng and Zhang, Zizhao and Ebrahimi, Sayna and Sun, Ruoxi and Zhang, Han and Lee, Chen-Yu and Ren, Xiaoqi and Su, Guolong and Perot, Vincent and Dy, Jennifer and others},
  booktitle={ECCV},
  pages={631--648},
  year={2022},
  organization={Springer}
}

@article{clora,
  title={C-lora: Continual low-rank adaptation for pre-trained models},
  author={Zhang, Xin and Bai, Liang and Yang, Xian and Liang, Jiye},
  journal={arXiv preprint arXiv:2502.17920},
  year={2025}
}

@article{wang2024hierarchical,
  title={Hierarchical decomposition of prompt-based continual learning: Rethinking obscured sub-optimality},
  author={Wang, Liyuan and Xie, Jingyi and Zhang, Xingxing and Huang, Mingyi and Su, Hang and Zhu, Jun},
  journal={Neurips},
  volume={36},
  year={2024}
}

@inproceedings{smith2023coda,
  title={Coda-prompt: Continual decomposed attention-based prompting for rehearsal-free continual learning},
  author={Smith, James Seale and Karlinsky, Leonid and Gutta, Vyshnavi and Cascante-Bonilla, Paola and Kim, Donghyun and Arbelle, Assaf and Panda, Rameswar and Feris, Rogerio and Kira, Zsolt},
  booktitle={CVPR},
  pages={11909--11919},
  year={2023}
}

@article{dosovitskiy2020image,
  title={An image is worth 16x16 words: Transformers for image recognition at scale},
  author={Dosovitskiy, Alexey and Beyer, Lucas and Kolesnikov, Alexander and Weissenborn, Dirk and Zhai, Xiaohua and Unterthiner, Thomas and Dehghani, Mostafa and Minderer, Matthias and Heigold, Georg and Gelly, Sylvain and others},
  journal={arXiv preprint arXiv:2010.11929},
  year={2020}
}

@article{hu2022lora,
  title={Lora: Low-rank adaptation of large language models.},
  author={Hu, Edward J and Shen, Yelong and Wallis, Phillip and Allen-Zhu, Zeyuan and Li, Yuanzhi and Wang, Shean and Wang, Lu and Chen, Weizhu and others},
  journal={ICLR},
  volume={1},
  number={2},
  pages={3},
  year={2022}
}

@inproceedings{yu2025fm,
  title={FM-LoRA: Factorized Low-Rank Meta-Prompting for Continual Learning},
  author={Yu, Xiaobing and Yang, Jin and Wu, Xiao and Qiu, Peijie and Liu, Xiaofeng},
  booktitle={CVPR Workshop},
  pages={6409--6418},
  year={2025}
}

@inproceedings{si,
  title={Continual learning through synaptic intelligence},
  author={Zenke, Friedemann and Poole, Ben and Ganguli, Surya},
  booktitle={International conference on machine learning},
  pages={3987--3995},
  year={2017},
  organization={PMLR}
}

@inproceedings{cllora,
  title={CL-LoRA: Continual Low-Rank Adaptation for Rehearsal-Free Class-Incremental Learning},
  author={He, Jiangpeng and Duan, Zhihao and Zhu, Fengqing},
  booktitle={Proceedings of the Computer Vision and Pattern Recognition Conference},
  pages={30534--30544},
  year={2025}
}

@article{sprompt,
  title={S-prompts learning with pre-trained transformers: An occam’s razor for domain incremental learning},
  author={Wang, Yabin and Huang, Zhiwu and Hong, Xiaopeng},
  journal={Advances in Neural Information Processing Systems},
  volume={35},
  pages={5682--5695},
  year={2022}
}

@inproceedings{SEMA,
  title={Self-expansion of pre-trained models with mixture of adapters for continual learning},
  author={Wang, Huiyi and Lu, Haodong and Yao, Lina and Gong, Dong},
  booktitle={Proceedings of the Computer Vision and Pattern Recognition Conference},
  pages={10087--10098},
  year={2025}
}

@article{adamadapter,
  title={Revisiting class-incremental learning with pre-trained models: Generalizability and adaptivity are all you need},
  author={Zhou, Da-Wei and Cai, Zi-Wen and Ye, Han-Jia and Zhan, De-Chuan and Liu, Ziwei},
  journal={International Journal of Computer Vision},
  volume={133},
  number={3},
  pages={1012--1032},
  year={2025},
  publisher={Springer}
}

@article{entanglement,
  title={Entanglement and the foundations of statistical mechanics},
  author={Popescu, Sandu and Short, Anthony J and Winter, Andreas},
  journal={Nature Physics},
  volume={2},
  number={11},
  pages={754--758},
  year={2006},
  publisher={Nature Publishing Group UK London}
}

@inproceedings{adapter,
  title={Parameter-efficient transfer learning for NLP},
  author={Houlsby, Neil and Giurgiu, Andrei and Jastrzebski, Stanislaw and Morrone, Bruna and De Laroussilhe, Quentin and Gesmundo, Andrea and Attariyan, Mona and Gelly, Sylvain},
  booktitle={International conference on machine learning},
  pages={2790--2799},
  year={2019},
  organization={PMLR}
}

@article{zhou2021ibot,
  title={ibot: Image bert pre-training with online tokenizer},
  author={Zhou, Jinghao and Wei, Chen and Wang, Huiyu and Shen, Wei and Xie, Cihang and Yuille, Alan and Kong, Tao},
  journal={arXiv preprint arXiv:2111.07832},
  year={2021}
}

@article{oquab2023dinov2,
  title={Dinov2: Learning robust visual features without supervision},
  author={Oquab, Maxime and Darcet, Timoth{\'e}e and Moutakanni, Th{\'e}o and Vo, Huy and Szafraniec, Marc and Khalidov, Vasil and Fernandez, Pierre and Haziza, Daniel and Massa, Francisco and El-Nouby, Alaaeldin and others},
  journal={arXiv preprint arXiv:2304.07193},
  year={2023}
}

@inproceedings{yu2026ladderedit,
  title={LadderEdit: Edit-Level Residual Compression for Memory-Efficient Lifelong Editing of LLMs},
  author={Yu, Xiaobing and Qiu, Peijie and Yang, Jin and Dong, Xuanzhao and Ma, Weiwei and An, Zhaoqi and Zhao, Xiaoqi and Liu, Xiaofeng},
  booktitle={Proceedings of the 2026 Conference on Empirical Methods in Natural Language Processing},
  pages={28738--28764},
  year={2026}
}

@inproceedings{ma2026u,
  title={U-Harmony: Enhancing Joint Training for Segmentation Models with Universal Harmonization},
  author={Ma, Weiwei and Yu, Xiaobing and Qiu, Peijie and Yang, Jin and Xiao, Pan and Zhao, Xiaoqi and Liu, Xiaofeng and Miyazaki, Tomo and Omachi, Shinichiro and Huang, Yongsong},
  booktitle={2026 IEEE 23rd International Symposium on Biomedical Imaging (ISBI)},
  pages={1--5},
  year={2026},
  organization={IEEE}
}

@article{yu2026fgcarl,
  title={FGCARL: Fisher-Guided Continuously Adaptive Representation Learning for Medical Image Segmentation},
  author={Yu, Xiaobing and Yang, Jin and Qiu, Peijie and Ma, Weiwei and Liu, Xiaofeng},
  journal={arXiv preprint arXiv:2611.16210},
  year={2026}
}

@inproceedings{yu2025harnessing,
  title={Harnessing Quantum Principles for Parameter-Efficient Continual Learning},
  author={Yu, Xiaobing and Ma, Weiwei and Yang, Jin and Qiu, Peijie and Wu, Xiao and Xiao, Pan and Liu, Xiaofeng},
  booktitle={AI That Keeps Up: NeurIPS 2025 Workshop on Continual and Compatible Foundation Model Updates}
}
\bibliographystyle{tmlr}

\appendix

\section{Appendix}

\subsection{Code Availability}

To facilitate reproducibility and encourage further research in Qu-LoRA, we will make our complete implementation publicly available upon acceptance.

\subsection{Quantum-Probability Background Used by Qu-LoRA}
\label{app:quantum_background}

This appendix reviews the quantum-probability ingredients used by Qu-LoRA as modeling inspiration. Qu-LoRA is a classical neural network method: it does not claim that LoRA adapters are physical quantum states, that training follows quantum dynamics, or that inference performs physical wavefunction collapse. The useful correspondence is operational. Quantum probability provides a language in which amplitudes coexist before probabilities are formed, phases induce constructive or destructive interference, and squared-amplitude normalization converts a superposed state into observable probabilities. Qu-LoRA instantiates these ideas as an amplitude-level adapter interaction mechanism for continual learning.

\subsubsection{Complex Amplitudes and Born-Rule Normalization}

In quantum probability, a state over a finite set of basis outcomes can be written as a complex-valued amplitude vector
\begin{equation}
|\psi\rangle = \sum_{i=0}^{n-1} c_i |i\rangle,
\end{equation}
where $c_i \in \mathbb{C}$ is a complex amplitude and $|i\rangle$ denotes a basis state. Each amplitude can be written as $c_i = |c_i|e^{\mathrm{i}\phi_i}$, where $|c_i|$ is the magnitude, $\phi_i$ is the phase, and $\mathrm{i}=\sqrt{-1}$. The Born rule converts amplitudes into probabilities:
\begin{equation}
P(i)=|c_i|^2,
\qquad
\sum_i |c_i|^2 = 1.
\end{equation}
Qu-LoRA uses this amplitude-to-probability structure as a modeling template. Adapter outputs are first represented as amplitude-like vectors, and probabilities are formed only after adapter amplitudes are combined.

\subsubsection{Phase-Dependent Interference}

The central property that motivates Qu-LoRA is phase-dependent interference. Consider two amplitude contributions with magnitudes $\alpha,\beta$ and phases $\phi_1,\phi_2$. Their superposition is
\begin{equation}
\Psi=\alpha e^{\mathrm{i}\phi_1}\psi_1+\beta e^{\mathrm{i}\phi_2}\psi_2.
\end{equation}
Taking the squared magnitude yields a cross term:
\begin{equation}
|\Psi|^2
=
\alpha^2|\psi_1|^2
+
\beta^2|\psi_2|^2
+
2\alpha\beta\cos(\phi_1-\phi_2)\langle \psi_1,\psi_2\rangle .
\end{equation}
When the relative phase is small, the cross term is positive and the two contributions reinforce each other. When the relative phase approaches $\pi$, the cross term becomes negative and the two contributions can suppress each other. This is the main computational reason for using a quantum-inspired formulation: unlike classical nonnegative averaging, amplitude-level superposition introduces explicit signed cross terms before probabilities are formed.

\subsubsection{Measurement-Inspired Readout}

In physical quantum mechanics, measurement has a precise operational meaning involving projection operators and post-measurement states. Qu-LoRA does not use physical measurement. Instead, it borrows the squared-amplitude normalization rule:
\begin{equation}
p(y=c\mid x)
=
\frac{|\Psi_c(x)|^2}
{\sum_{k}|\Psi_k(x)|^2}.
\end{equation}
This readout is ``measurement-inspired'' only in the sense that a superposed amplitude vector is converted into observable class probabilities. The input $x$ determines each adapter's amplitude response, while learned phases and coherence gates determine how adapter evidence interferes.

\subsubsection{Zeno-Style State Survival}

The quantum Zeno effect states that repeated observation can inhibit transitions away from a state. Qu-LoRA uses only this intuition: old task behavior should remain observable even when old adapters are allowed to move. Operationally, Qu-LoRA protects output-state survival rather than freezing raw parameters. After a task is learned, the model stores a compact reference distribution over a task summary set. During later tasks, the current adapter bank is penalized if this reference behavior is no longer preserved.

\subsection{Qu-LoRA: Theoretical Analysis}
\label{app:theory}

\subsubsection{Preliminaries and Notation}

We first define the notation used in the theoretical description. For a neural network layer with input dimension $k$ and output dimension $d$, the base weight matrix is $W_0\in\mathbb{R}^{d\times k}$. A LoRA update for task $i$ is written as
\begin{equation}
\Delta W_i = A_iB_i,
\end{equation}
where $A_i\in\mathbb{R}^{d\times r}$, $B_i\in\mathbb{R}^{r\times k}$, and $r\ll \min(d,k)$. We denote the trainable parameters of adapter $i$ by $\theta_i=\{A_i,B_i\}$.

\begin{definition}[Vectorization Operator]
The vectorization operator $\mathrm{vec}: \mathbb{R}^{d\times k}\rightarrow \mathbb{R}^{dk}$ stacks a matrix into a vector:
\begin{equation}
\mathrm{vec}(M)
=
[m_{11},m_{21},\ldots,m_{d1},m_{12},\ldots,m_{dk}]^\top .
\end{equation}
\end{definition}

\subsubsection{Ambient Hilbert Embedding of LoRA Updates}

We use the ambient Euclidean space $\mathbb{R}^{dk}$ as an analysis space for LoRA updates. This does not imply that the set of fixed-rank LoRA matrices is itself a Hilbert space. In fact, fixed-rank matrices are not closed under addition. Instead, each LoRA update can be embedded into the ambient Euclidean Hilbert space through vectorization.

\begin{proposition}[Ambient Embedding of LoRA Updates]
Each LoRA update $\Delta W_i=A_iB_i$ can be represented by a normalized vector
\begin{equation}
u_i
=
\frac{\mathrm{vec}(\Delta W_i)}
{\|\mathrm{vec}(\Delta W_i)\|_2+\epsilon}
=
\frac{\mathrm{vec}(A_iB_i)}
{\|\mathrm{vec}(A_iB_i)\|_2+\epsilon},
\end{equation}
where $\epsilon>0$ avoids division by zero. The vector $u_i$ is used only as a quantum-inspired state representation for similarity analysis, not as a physical quantum state.
\end{proposition}

\begin{proof}
The vector $\mathrm{vec}(A_iB_i)$ lies in $\mathbb{R}^{dk}$. Normalizing it by its Euclidean norm gives a unit-norm representation up to numerical tolerance. The denominator includes $\epsilon$ because LoRA commonly initializes one factor to zero, in which case $\Delta W_i=0$ at initialization. This construction embeds LoRA updates into the ambient Euclidean space but does not require the fixed-rank LoRA set itself to be a vector space.
\end{proof}

\paragraph{Remark on task overlap.}
Qu-LoRA does not require task states to be orthogonal. In fact, related tasks are expected to share structure. Their degree of interaction is explicitly modeled by a coherence matrix, rather than assumed away through random high-dimensional orthogonality.

\subsubsection{Amplitude Normalization When Adding Tasks}

Qu-LoRA assigns each task adapter a participation magnitude $\alpha_i\ge 0$. These magnitudes satisfy
\begin{equation}
\sum_{i=1}^{t}\alpha_i^2=1
\end{equation}
after $t$ tasks. This mirrors Born-rule normalization, but here it is used as a classical normalization constraint on adapter participation.

\begin{proposition}[Amplitude Normalization]
When adding a new task and increasing the number of adapters from $t-1$ to $t$, one simple initialization that preserves $\sum_i\alpha_i^2=1$ is
\begin{equation}
\alpha_i^{(t)}
=
\begin{cases}
\alpha_i^{(t-1)}\sqrt{\frac{t-1}{t}}, & i<t,\\[3pt]
\frac{1}{\sqrt{t}}, & i=t.
\end{cases}
\end{equation}
\end{proposition}

\begin{proof}
Before adding task $t$, assume $\sum_{i=1}^{t-1}(\alpha_i^{(t-1)})^2=1$. After rescaling old amplitudes and adding $\alpha_t^{(t)}=1/\sqrt{t}$, we have
\begin{equation}
\sum_{i=1}^{t}(\alpha_i^{(t)})^2
=
\frac{t-1}{t}\sum_{i=1}^{t-1}(\alpha_i^{(t-1)})^2+\frac{1}{t}
=
\frac{t-1}{t}+\frac{1}{t}
=
1.
\end{equation}
\end{proof}

\subsubsection{Superposition-Inspired Adapter Representation}

For input $x$, adapter $i$ produces logits $z_i(x)\in\mathbb{R}^{C_{\mathrm{cls}}}$ over the currently observed class set. Qu-LoRA converts logits into a class-amplitude vector:
\begin{equation}
a_i(x)
=
\sqrt{
\frac{\mathrm{softmax}(z_i(x)/\tau)+\epsilon}
{1+C_{\mathrm{cls}}\epsilon}
},
\end{equation}
where $\tau$ is a temperature and $C_{\mathrm{cls}}$ is the number of classes. This normalization keeps the squared amplitudes approximately normalized while avoiding numerical zeros.

Each adapter response is then represented as
\begin{equation}
\psi_i(x)
=
\alpha_i g_i e^{\mathrm{i}\phi_i}a_i(x),
\end{equation}
where $g_i=\sigma(c_i)\in(0,1)$ is a coherence gate and $\phi_i$ is a phase. After $t$ tasks, the superposed adapter response is
\begin{equation}
\Psi(x)
=
\sum_{i=1}^{t}
\alpha_i g_i e^{\mathrm{i}\phi_i}a_i(x).
\end{equation}

Taking the squared magnitude gives
\begin{equation}
|\Psi(x)|^2
=
\sum_{i=1}^{t}
\alpha_i^2g_i^2
\big(a_i(x)\odot a_i(x)\big)
+
\sum_{i<j}
2\alpha_i\alpha_jg_ig_j
\cos(\phi_i-\phi_j)
\big(a_i(x)\odot a_j(x)\big),
\end{equation}
where $\odot$ denotes element-wise multiplication over the class dimension.

The second term is the central role of the quantum-inspired formulation. Classical adapter averaging combines already-normalized predictions with nonnegative weights and can only interpolate among adapter outputs. Qu-LoRA instead combines adapter evidence in an amplitude space before probabilities are formed. The squared-magnitude readout then creates explicit cross-adapter terms controlled by relative phases. This allows related adapters to amplify shared evidence and conflicting adapters to suppress one another.

\subsubsection{Coherence Matrix and Phase Geometry}

Qu-LoRA estimates task relatedness from frozen-backbone feature statistics. For task $i$, let $\mu_i$ be the mean feature, $\Sigma_i$ the covariance, and $p_i$ an empirical distributional summary. We define a multi-order preparation score
\begin{equation}
E_{ij}
=
\frac{1}{3}
\left[
F(\mu_i,\mu_j)
+
S(\Sigma_i,\Sigma_j)
+
D_{\mathrm{sim}}(p_i,p_j)
\right],
\end{equation}
where $F$ measures first-order mean alignment, $S$ measures second-order covariance alignment, and $D_{\mathrm{sim}}$ measures distributional similarity.

The score $E_{ij}$ is not physical entanglement. It is a classical preparation signal. Qu-LoRA converts it into a coherence matrix
\begin{equation}
C=\Pi_{\mathrm{PSD}}(E),
\end{equation}
where $\Pi_{\mathrm{PSD}}$ symmetrizes $E$, clips negative eigenvalues, reconstructs the matrix, rescales it to have unit diagonal, and clips off-diagonal entries to $[0,1]$ for numerical stability. The resulting $C_{ij}$ controls whether task adapters are allowed to interact.

Phases are assigned by minimizing
\begin{equation}
\mathcal{L}_{\mathrm{phase}}
=
\sum_{i<j}
\left[
\cos(\phi_i-\phi_j)
-
\cos\!\left(\pi(1-C_{ij})\right)
\right]^2.
\end{equation}
When $C_{ij}\approx 1$, this objective encourages phase alignment and constructive interference. When $C_{ij}\approx 0$, it discourages constructive alignment and reduces coherent interaction. In multi-task sequences, the objective defines a global phase geometry that best satisfies all pairwise coherence constraints; it does not require perfect pairwise opposition for every weakly related pair.

\subsubsection{Measurement-Inspired Real-Valued Adapter Readout}

For analysis, one may also define a real-valued effective adapter update by taking the real part of the complex amplitude combination:
\begin{equation}
\Delta W_{\mathrm{eff}}
=
\mathrm{Re}
\left[
\sum_{i=1}^{t}
\alpha_i e^{\mathrm{i}\phi_i}g_i(A_iB_i)
\right]
=
\sum_{i=1}^{t}
\alpha_i\cos(\phi_i)g_i(A_iB_i).
\end{equation}
This expression is a measurement-inspired readout of the adapter bank. It is not a physical expectation value. Its purpose is to show how phases create signed adapter contributions, distinguishing Qu-LoRA from nonnegative parameter or prediction averaging.

\subsubsection{Coherence Gate Design}

The coherence gate is defined as
\begin{equation}
g_i=\sigma(c_i)=\frac{1}{1+e^{-c_i}},
\end{equation}
where $c_i\in\mathbb{R}$ is learned. The sigmoid gate is used because it is bounded, smooth, monotonic, and independently parameterized for each task. Other bounded monotonic gates are possible; our ablations empirically compare alternatives.

It is important to distinguish the coherence gate from the classification softmax. The classification softmax normalizes class probabilities within one adapter:
\begin{equation}
p_i(y=k\mid x)
=
\frac{\exp(z_{ik}(x))}
{\sum_{\ell}\exp(z_{i\ell}(x))}.
\end{equation}
The coherence gate instead controls the task-level contribution of adapter $i$. Using a softmax over task gates would force adapters to compete globally, whereas Qu-LoRA allows multiple adapters to remain simultaneously active.

\subsubsection{Born-Rule-Style Readout for Task-ID-Free Inference}

During inference, Qu-LoRA does not perform physical measurement collapse. Instead, it uses a Born-rule-style squared-amplitude readout. The input $x$ determines each adapter amplitude $a_i(x)$, and the learned phases and gates determine how adapter evidence interferes. The final prediction is computed as
\begin{equation}
p(y=c\mid x)
=
\frac{|\Psi_c(x)|^2}
{\sum_{k=1}^{C_{\mathrm{cls}}}|\Psi_k(x)|^2},
\qquad
\hat{y}=\arg\max_c p(y=c\mid x).
\end{equation}
This provides task-ID-free inference because the model does not select a discrete adapter or require a separate task classifier. All learned adapters contribute to the superposed amplitude state, and the final class distribution is obtained directly from the squared magnitude.

Compared with classical adapter averaging,
\begin{equation}
p_{\mathrm{avg}}(y\mid x)
=
\sum_i w_i p_i(y\mid x),
\qquad
w_i\ge 0,
\quad
\sum_i w_i=1,
\end{equation}
Qu-LoRA combines amplitudes before probability formation:
\begin{equation}
\Psi(x)
=
\sum_i \alpha_i g_i e^{\mathrm{i}\phi_i}a_i(x).
\end{equation}
The distinction is the cross-adapter interference term produced by $|\Psi(x)|^2$. This enables constructive or suppressive evidence interactions that are unavailable to nonnegative post-hoc averaging.

\subsubsection{Coherence-Controlled Gradient Flow}

During training on task $t$, previous adapters are not frozen. Instead, the gradient applied to an earlier adapter $i<t$ is scaled by its coherence with the current task:
\begin{equation}
\nabla_{\theta_i}\mathcal{L}_{\mathrm{task}}
\leftarrow
\rho C_{it}\nabla_{\theta_i}\mathcal{L}_{\mathrm{task}},
\qquad i<t,
\end{equation}
where $\rho\in[0,1]$ controls the global strength of coherence-bounded cross-task updates. When $\rho=0$, previous adapters receive no task gradient and the method reduces to a frozen-adapter variant. When $\rho>0$, related adapters can receive controlled updates, with the strength determined by $C_{it}$. This opens update channels for related tasks while suppressing updates to weakly related tasks.

\subsubsection{Zeno-Style State Survival}

Because old adapters remain trainable, Qu-LoRA needs a protection mechanism that preserves old task behavior without freezing raw parameters. After task $i$ is learned, Qu-LoRA stores a compact reference output distribution $q_i$ on a small task summary set or class prototypes. During later training, the current adapter bank induces an updated distribution $\tilde q_i$ on the same summary inputs.

We measure state survival using the fidelity-like score
\begin{equation}
s_i
=
\left(
\sum_{c=1}^{C_{\mathrm{cls}}}
\sqrt{q_i(c)\tilde q_i(c)+\epsilon}
\right)^2.
\end{equation}
The Zeno-style survival loss is
\begin{equation}
\mathcal{L}_{\mathrm{Zeno}}
=
\sum_{i<t}g_i(1-s_i).
\end{equation}
This loss is inspired by the quantum Zeno effect, but operationally it protects old task output states rather than raw parameter positions. An adapter may move if its observable task behavior is preserved or improved; the penalty activates when later training causes a transition away from the protected old-task state.

\subsubsection{Optional Gradient-Bounding Regularizer}

When used, the measurement-inspired gradient regularizer penalizes excessively large gradients to old adapters:
\begin{equation}
\mathcal{L}_{\mathrm{Meas}}
=
\lambda_m
\sum_{i<t}
\mathrm{ReLU}
\left(
\|\nabla_{\theta_i}\mathcal{L}_{\mathrm{task}}\|_2
-
\frac{\gamma}{\|\theta_i\|_2+\epsilon}
\right).
\end{equation}
This term limits large updates to well-established adapters by applying a smaller threshold to adapters with larger parameter norms. If this regularizer is included in the total objective, the direction above is important: the penalty activates when the gradient norm exceeds the threshold.

\subsubsection{Training Objective}

The main training objective for task $t$ is
\begin{equation}
\mathcal{L}_{\mathrm{total}}
=
\mathcal{L}_{\mathrm{task}}
+
\lambda_{\mathrm{phase}}\mathcal{L}_{\mathrm{phase}}
+
\lambda_{\mathrm{Zeno}}\mathcal{L}_{\mathrm{Zeno}}
+
\lambda_{\mathrm{Coh}}\mathcal{L}_{\mathrm{Coh}}
+
\lambda_{\mathrm{Meas}}\mathcal{L}_{\mathrm{Meas}},
\end{equation}
where
\begin{equation}
\mathcal{L}_{\mathrm{Coh}}
=
\sum_{i\le t}(1-g_i)^2
\end{equation}
prevents coherence gates from collapsing into inactive independent adapters. If $\mathcal{L}_{\mathrm{Meas}}$ is not used in a given experiment, we set $\lambda_{\mathrm{Meas}}=0$.

\subsubsection{Summary of the Quantum-Inspired Formulation}

Qu-LoRA is a classical continual learning method inspired by quantum probability. It does not satisfy, nor does it attempt to satisfy, the physical postulates of quantum mechanics. Its advantage is computational: adapter responses are represented as amplitudes, phases induce constructive or suppressive cross-adapter interference, coherence controls which adapters interact, and a squared-amplitude readout converts the superposed adapter state into class probabilities.

The key distinction from classical averaging is therefore
\begin{equation}
\text{classical averaging:}
\quad
p(y\mid x)=\sum_i w_i p_i(y\mid x),
\quad w_i\ge 0,
\end{equation}
versus
\begin{equation}
\text{Qu-LoRA:}
\quad
\Psi(x)=\sum_i \alpha_i g_i e^{\mathrm{i}\phi_i}a_i(x),
\quad
p(y=c\mid x)=\frac{|\Psi_c(x)|^2}{\sum_k|\Psi_k(x)|^2}.
\end{equation}
Classical averaging combines predictions after each adapter has already formed probabilities. Qu-LoRA combines amplitudes before probability formation, yielding explicit cross-adapter interference terms. This amplitude-level interaction space is the core reason the quantum-inspired formulation is useful for non-frozen continual learning.

\subsection{Qu-LoRA's Configuration and Summarization}

\subsubsection{Parameter Initialization}

The quantum-probability-inspired formulation requires careful initialization to ensure stable amplitude-level interaction and effective learning from the first task:

\begin{itemize}
\item Following the Born rule normalization requirement $\sum_{i=0}^{n-1} |\alpha_i|^2 = 1$, amplitudes are initialized to ensure equal contribution when new tasks are added. When learning task $n$, existing amplitudes are rescaled according to the amplitude-normalization rule in Proposition 2 to maintain normalization.

\item  Phases are determined by minimizing Eq.~\eqref{eq:phase_dynamics} based on task-coherence scores. This ensures proper interference patterns that enable constructive interference between related tasks and destructive interference between unrelated tasks.

\item These learnable parameters control the quantum coherence of each task through $\sigma(c_i) = 1/(1 + e^{-c_i})$. They are optimized during training to balance cross-adapter interaction with gradient stability.

\item Following standard LoRA practice, $A_i$ matrices are initialized using appropriate initialization schemes while $B_i$ matrices are initialized to zero, ensuring $\Delta W_i = A_i B_i = 0$ initially.

\item For each task $i$, the mean $\mu_i$, covariance $\Sigma_i$, and distribution $p_i$ are computed from forward passes on the task's validation data, enabling task-coherence estimation between tasks.
\end{itemize}

\subsubsection{Summarization}

Qu-LoRA does not constitute a physical quantum mechanical system and does not aim to satisfy the postulates of quantum mechanics. Instead, it instantiates a \emph{classical} amplitude--interference mechanism motivated by quantum probability:

\begin{itemize}
\item Adapter responses are combined at the \emph{amplitude level} (before probability formation), which yields explicit cross-adapter terms after squared-magnitude readout.
\item Relative phases induce signed cross-adapter interactions via $\cos(\phi_i-\phi_j)$, enabling constructive or destructive interference between adapters.
\item A Born-rule-style squared-amplitude readout converts the superposed amplitudes into class probabilities, enabling task-ID-free prediction.
\end{itemize}

Compared with classical post-probability averaging $p(y\mid x)=\sum_i w_i p_i(y\mid x)$ with $w_i\ge 0$, Qu-LoRA combines evidence before probability formation, which can represent both reinforcement and suppression effects through phase-controlled cross terms. In practice, this provides a controllable interaction space for non-frozen continual learning rather than a claim of quantum advantage.

\subsection{Implementation Details}

We implement Qu-LoRA using PyTorch with all experiments conducted on NVIDIA A100 GPUs. For the LoRA adaptation, we set the rank $r = 16$ across all experiments, which provides a good balance between model capacity and computational efficiency. The low-rank matrices $A_i \in \mathbb{R}^{d \times 16}$ are initialized using Kaiming initialization to ensure proper gradient flow, while $B_i \in \mathbb{R}^{16 \times k}$ are initialized to zero, ensuring that each task starts with no modification to the pre-trained weights ($\Delta W_i = A_i B_i = 0$).

The training procedure for each task consists of 20 epochs using the Adam optimizer with a learning rate of $1 \times 10^{-4}$ and weight decay of 0.1 to prevent overfitting. We apply gradient clipping with a maximum norm of 1.0 to ensure training stability, particularly important when dealing with non-frozen adapters and complex gradient flows. The batch size is set to 128 for CIFAR-100 and ImageNet-R, and 64 for CUB-200 due to memory constraints. Standard image preprocessing is applied, including resizing to $224 \times 224$ pixels, normalization using ImageNet statistics (mean=[0.485, 0.456, 0.406], std=[0.229, 0.224, 0.225]), and standard data augmentation techniques including random horizontal flipping and random cropping with padding.

For the quantum-inspired components, amplitudes $\alpha_i$ are initialized uniformly as $1/\sqrt{n}$ when $n$ tasks are present, ensuring initial equal contribution from all tasks while satisfying the Born rule normalization. The coherence parameters $c_i$ are initialized to 2.0, yielding $\sigma(c_i) \approx 0.88$, which maintains strong quantum coherence while allowing gradient flow. These parameters are learned alongside the LoRA matrices using the same Adam optimizer. The phase optimization is solved using a closed-form approximation based on the entanglement structure. For each task $i$, we assign phases using $\phi_i^{(n)} = \pi \cdot (1 - \bar{E}_i)$ where $\bar{E}_i = \frac{1}{n}\sum_{j=0}^{n-1} E_{ij}$ is the average entanglement with all other tasks. This linear mapping ensures highly entangled tasks (large $\bar{E}_i$) receive phases near 0 for constructive interference, while independent tasks (small $\bar{E}_i$) receive phases near $\pi$ for destructive interference. This approach is computationally efficient with $O(n^2)$ complexity and provides stable, interpretable phase assignments without requiring iterative optimization.

Based on extensive hyperparameter sensitivity analysis, we set the critical quantum mechanism parameters as follows. The entanglement threshold $\tau_{\text{ent}} = 0.4$ was selected as it achieves optimal performance while maintaining robustness across the range [0.3, 0.6]. The gradient flow parameter $\rho = 0.5$ provides the best trade-off between allowing controlled old-adapter updates and preventing catastrophic forgetting, as demonstrated in our ablation studies. For the interference coefficient $\alpha_{in}(E_{in}) = \beta \cdot \tanh(k(E_{in} - \tau_{\text{ent}})) \cdot E_{in}$, we set $\beta = 0.6$ which yields optimal performance with robust performance across $\beta \in [0.0, 1.0]$, and $k = 10.0$ to create sharp transitions at the entanglement threshold.

The regularization weights were carefully tuned through grid search on validation sets. The coherence preservation weight $\lambda_c = 0.1$ maintains quantum superposition effectively, with performance remaining stable across the range $[10^{-2}, 10^{-1}]$. The Quantum Zeno regularization weight $\lambda_z = 0.1$ provides optimal parameter protection, achieving best accuracy with robustness for $\lambda_z \in [10^{-2}, 10^{-1}]$. Beyond these ranges, performance degrades significantly: too small values fail to provide adequate regularization, while too large values overly constrain the model. We set the entanglement maintenance weight $\lambda_e = 0.01$ and uncertainty-inspired gradient bounding weight $\lambda_m = 0.001$, with $\gamma = 0.1$ and $\epsilon = 10^{-8}$ in the gradient bound computation.

The entanglement statistics ($\mu_i$, $\Sigma_i$, and distribution $p_i$) are computed using the full validation set after each task completes training. Features are extracted from the penultimate layer of the vision transformer, resulting in 768-dimensional vectors for ViT-B/16. To ensure numerical stability in computing the covariance matrices and KL divergences, we add a small diagonal term ($10^{-6}I$) to covariance matrices and use log-space computations for probability distributions. The multi-order entanglement scores are computed for all task pairs and cached to avoid redundant calculations during training.

During inference, the quantum superposition is computed efficiently by first calculating all task outputs $f_i(x)$ in parallel, then applying the phase-based interference pattern. To maintain numerical precision, we perform the complex amplitude calculations in float32 even when using mixed precision training for other components. All experiments use fixed random seeds (12345 for model initialization, task order determined by dataset defaults) to ensure reproducibility, and we report results averaged over 3 independent runs with different random seeds for the LoRA initialization and data shuffling.

\begin{figure}[t]
    \centering
\includegraphics[width=1\linewidth]{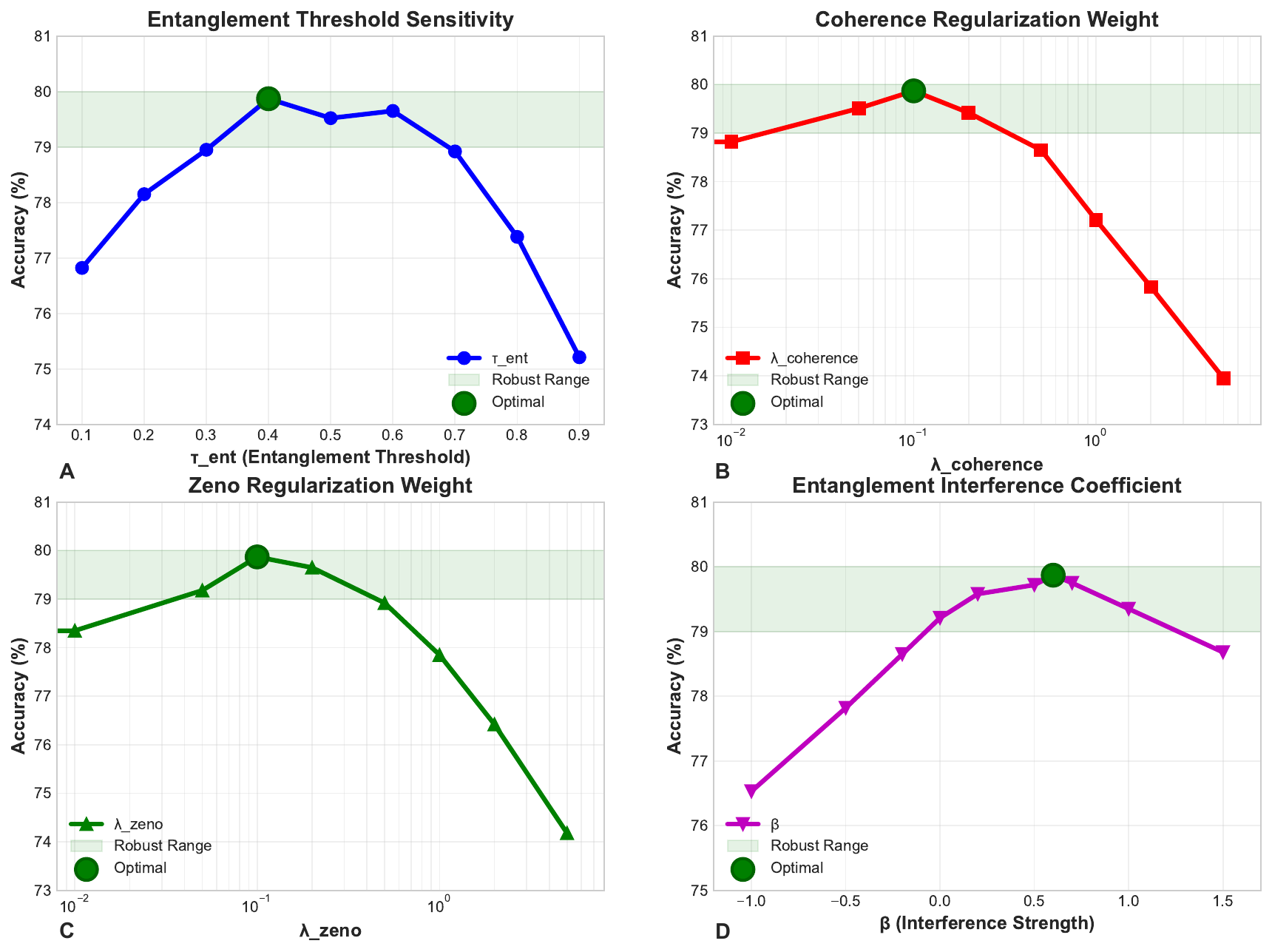}
\caption{\textbf{Hyperparameter sensitivity analysis on Split ImageNet-R after 10 tasks.} We evaluate the robustness of Qu-LoRA's key hyperparameters by varying each while keeping others fixed at optimal values. \textbf{(A) Entanglement threshold $\tau_{\text{ent}}$} has performance peaks at 0.4 and remains stable within [0.3, 0.6]. \textbf{(B) Coherence regularization $\lambda_c$}: Optimal at 0.1 with robustness across $[10^{-2}, 10^{-1}]$. \textbf{(C) Zeno regularization $\lambda_z$} has best performance at 0.1, robust within $[10^{-2}, 10^{-1}]$. Insufficient regularization causes forgetting; excessive regularization prevents learning. \textbf{(D) Interference strength $\beta$} peaks at 0.6 with broad stability across [0.0, 1.0]. Negative values reverse gradient flow, while values above 1.0 cause training instability.}
\label{fig:sensitivity}
\end{figure}

\subsection{Additional Ablation Study}

In this section, we have conducted more ablation studies to verify the robustness of our proposed Qu-LoRA.

\subsubsection{Performance on different pretrained models with more tasks}

We conduct more experiments with different pre-trained models and a larger number of tasks in Tab.~\ref{tab:Qu_cifar_imagenet}. Across both pretrained backbones and longer task sequences, Qu-LoRA delivers consistently strong performance. Under iBOT-21K \citep{zhou2021ibot}, it matches or surpasses all LoRA-based baselines on CIFAR-100 and ImageNet-R in terms of both final and cumulative accuracy, while also achieving lower forgetting. Importantly, when switching to the DINO-1K \citep{oquab2023dinov2} pre-training, Qu-LoRA remains the best or near-best among LoRA methods on all three metrics and both datasets, indicating that its gains are not tied to a particular pretrained model but transfer robustly across different pretrained models (PTMs). 

\begin{table}[t]
\caption{Overall performance comparison on CIFAR-100 ($N=10$) and ImageNet-R ($N=40$). We present Final Average Accuracy (FA), Cumulative Average Accuracy (CA), and Average Forgetting Measure (FM) of all methods under different pre-trained models.}
\centering
\resizebox{0.9\linewidth}{!}{%
		\begin{tabular}{@{}lcccccccccc }
			\toprule
\multicolumn{1}{c}{\multirow{2}{*}{PTM}} & \multicolumn{1}{c}{\multirow{2}{*}{Method}} & \multicolumn{3}{c}{CIFAR-100 ($N=10$)} & \multicolumn{3}{c}{Imagenet-R ($N=40$)} \\ \cmidrule(l){3-5} \cmidrule(r){6-8}
\multicolumn{1}{c}{}                     & \multicolumn{1}{c}{}                        & \multicolumn{1}{c}{\textbf{FA} ($\uparrow$)} & \multicolumn{1}{c}{\textbf{CA}($\uparrow$)} & \multicolumn{1}{c}{\textbf{FM}($\downarrow$)} & \multicolumn{1}{c}{\textbf{FA} ($\uparrow$)} & \multicolumn{1}{c}{\textbf{CA}($\uparrow$)} & \multicolumn{1}{c}{\textbf{FM}($\downarrow$)} \\ \midrule
\multirow{5}{*}{iBOT-21K \citep{zhou2021ibot}}         &HiDe-Prompt & $\textbf{92.51} \pm 0.11$ & $\textbf{97.25} \pm 0.01$ & $\textbf{1.57} \pm 0.20$ & $69.39 \pm 0.73$ & $74.70 \pm 0.69$ & $8.16 \pm 0.47$ \\
&InfLoRA  & $83.28 \pm 0.49$ & $87.85 \pm 0.49$ & $3.32 \pm 0.94$ & $65.98 \pm 0.71$ & $69.39 \pm 0.67$ & $8.32 \pm 0.69$ \\
&SD-LoRA & $88.57 \pm 0.64$ & $91.81 \pm 0.30$ & $2.07 \pm 0.13$ & $73.15 \pm 0.39$ & $76.73 \pm 0.25$ & $7.86 \pm 0.53$ \\
&CL-LoRA    & $88.39 \pm 0.17$ & $91.67 \pm 0.27$ & $1.97 \pm 0.13$ & $75.14 \pm 0.72$ & $79.90 \pm 0.53$ & $7.37 \pm 0.56$ \\

& \textbf{Qu-LoRA} & $91.22 \pm 0.23$ & $95.03 \pm 0.21$ & $1.65 \pm 0.25$ & $\textbf{76.41} \pm 0.37$ & $\textbf{81.59} \pm 0.73$ & $\textbf{6.03} \pm 0.55$ \\ 
\midrule
\multirow{5}{*}{DINO-1K \citep{oquab2023dinov2}} 
&HiDe-Prompt & $\textbf{90.51} \pm 0.11$ & $\textbf{95.25} \pm 0.03$ & $\textbf{1.26} \pm 0.20$ & $67.36 \pm 0.74$ & $71.39 \pm 0.46$ & $8.45 \pm 0.79$ \\
&InfLoRA  & $81.54 \pm 0.56$ & $85.33 \pm 0.52$ & $5.32 \pm 0.42$ & $63.58 \pm 0.79$ & $66.45 \pm 0.66$ & $9.32 \pm 1.69$ \\
&SD-LoRA & $85.29 \pm 0.71$ & $88.81 \pm 0.47$ & $6.10 \pm 0.38$ & $70.25 \pm 0.51$ & $73.73 \pm 0.39$ & $7.86 \pm 1.07$ \\
&CL-LoRA    & $86.39 \pm 0.32$ & $91.60 \pm 0.14$ & $4.79 \pm 0.137$ & $72.41 \pm 0.69$ & $75.93 \pm 0.27$ & $7.73 \pm 0.88$ \\

& \textbf{Qu-LoRA} & $89.35 \pm 0.41$ & $94.22 \pm 0.11$ & $1.77 \pm 0.31$ & $\textbf{74.81} \pm 0.44$ & $\textbf{80.25} \pm 0.37$ & $\textbf{6.57} \pm 0.78$ \\
\bottomrule
\end{tabular}}

  \label{tab:Qu_cifar_imagenet}

\end{table}

\subsubsection{Hyperparameter Sensitivity Analysis}

We conduct comprehensive sensitivity analysis to understand the robustness of Qu-LoRA's key hyperparameters, with results shown in Fig.~\ref{fig:sensitivity}. Each plot varies a single hyperparameter while keeping others fixed at their optimal values, evaluating performance on the Split ImageNet-R validation set after 10 tasks.

The entanglement threshold $\tau_{\text{ent}}$ determines which tasks are considered related versus independent. Performance peaks at $\tau_{\text{ent}} = 0.4$. Below 0.3, the model treats too many unrelated tasks as entangled, causing negative interference. Above 0.6, it fails to identify genuinely related tasks, missing opportunities for beneficial knowledge transfer.

The coherence regularization weight $\lambda_c$ controls how strongly quantum superposition is maintained. Optimal performance occurs at $\lambda_c = 0.1$, with stable results across $[10^{-2}, 10^{-1}]$. Smaller values ($< 10^{-2}$) allow tasks to de-cohere prematurely, losing quantum interference. Larger values ($> 10^{0}$) overly constrain the coherence gates, preventing task-specific adaptation.

The Quantum Zeno regularization $\lambda_z$ protects old-task output states rather than raw parameter positions. Performance peaks at $\lambda_z = 0.1$. Insufficient regularization ($< 10^{-2}$) leads to catastrophic forgetting, while excessive regularization ($> 10^{0}$) prevents beneficial parameter updates, reducing to near-frozen adapter behavior.

The interference strength parameter $\beta$ in the entanglement coefficient $\alpha_{in}(E_{in}) = \beta \cdot \tanh(k(E_{in} - \tau_{\text{ent}})) \cdot E_{in}$ scales gradient flow between tasks. Optimal performance occurs at $\beta = 0.6$.

These sensitivity analyses demonstrate that Qu-LoRA maintains stable performance across reasonable hyperparameter ranges, making it practical for deployment without extensive tuning.

\begin{table}[t]
\centering
\caption{Comparison of activation functions for coherence gating. Only sigmoid satisfies all required properties.}
\label{tab:coherence_functions}
\small
\begin{tabular}{lccccc}
\hline
Function & Independent & Bounded & Smooth & Monotonic & Interpretable \\
\hline
Sigmoid   & \checkmark & \checkmark & \checkmark & \checkmark & \checkmark \\
Tanh      & \checkmark & \checkmark & \checkmark & \checkmark & $\times$ \\
Softmax   & $\times$   & \checkmark & \checkmark & -          & $\times$ \\
ReLU      & \checkmark & $\times$   & $\times$   & \checkmark & $\times$ \\
Softplus  & \checkmark & $\times$   & \checkmark & \checkmark & $\times$ \\
\hline
\end{tabular}
\end{table}

\begin{table}[!t]
\centering
\caption{Coherence gate variations on Split CIFAR-100 (10 tasks).}
\label{tab:coherence_performance}
\small
\begin{tabular}{lccc}
\hline
Coherence Function & FA (\%) & FM (\%) & CA (\%) \\
\hline
$\sigma(c_i) = \text{tanh}(c_i)$ & 88.73 $\pm$ 0.52 & 2.45 $\pm$ 0.38 & 90.82 $\pm$ 0.48 \\
$\sigma(c_i) = \text{learned constant}$ & 87.95 $\pm$ 0.43 & 2.78 $\pm$ 0.31 & 90.15 $\pm$ 0.39 \\
$\sigma(c_i) = \text{softplus}(c_i)$ & 87.26 $\pm$ 0.68 & 3.12 $\pm$ 0.45 & 89.95 $\pm$ 0.55 \\
$\sigma(c_i) = \text{ReLU}(c_i)/\max$ & 85.91 $\pm$ 0.95 & 3.89 $\pm$ 0.61 & 88.67 $\pm$ 0.78 \\
$\sigma(c_i) = \text{softmax}(\mathbf{c})_i$ & 83.15 $\pm$ 1.23 & 5.89 $\pm$ 0.85 & 86.42 $\pm$ 1.05 \\
$\sigma(c_i) = 1$ (no gate) & 76.35 $\pm$ 2.87 & 18.73 $\pm$ 2.45 & 82.15 $\pm$ 2.23 \\
\hline
\textbf{$\sigma(c_i) = \text{sigmoid}(c_i)$ (Ours)} 
& \textbf{91.17 $\pm$ 0.09} 
& \textbf{1.17 $\pm$ 0.24} 
& \textbf{93.00 $\pm$ 0.31} \\
\hline
\end{tabular}
\end{table}

\begin{table}[!t]
\centering
\caption{Phase initialization strategies on Split CIFAR-100 (10 tasks).}
\label{tab:phase_initialization}
\begin{tabular}{lccc}
\hline
Phase Initialization Method & FA (\%) & FM (\%) & CA (\%) \\
\hline
Random: $\phi_i \sim \mathcal{U}(0, 2\pi)$ & 82.45 $\pm$ 1.23 & 5.87 $\pm$ 0.89 & 85.32 $\pm$ 1.15 \\
Uniform spacing: $\phi_i = 2\pi i/n$ & 84.12 $\pm$ 0.76 & 4.92 $\pm$ 0.65 & 86.89 $\pm$ 0.82 \\
All zeros: $\phi_i = 0$ & 85.38 $\pm$ 0.58 & 4.15 $\pm$ 0.42 & 87.95 $\pm$ 0.61 \\
Binary: $\phi_i \in \{0, \pi\}$ based on $E_{ij} > 0.5$ & 87.92 $\pm$ 0.41 & 2.89 $\pm$ 0.35 & 89.76 $\pm$ 0.45 \\
Linear: $\phi_i = \pi(1 - \bar{E}_i)$ where $\bar{E}_i = \text{mean}_j(E_{ij})$ & 88.65 $\pm$ 0.38 & 2.42 $\pm$ 0.31 & 90.43 $\pm$ 0.40 \\
\hline
\textbf{Ours (Entanglement-Aware Optimization)} & \textbf{91.17 $\pm$ 0.09} & \textbf{1.17 $\pm$ 0.24} & \textbf{93.00 $\pm$ 0.31} \\
\hline
\end{tabular}
\end{table}

\subsubsection{Coherence Gate Analysis}
We compared candidate functions in Tab.~\ref{tab:coherence_functions} and further demonstrate their performance in Tab.~\ref{tab:coherence_performance}. The coherence gate function substantially affects Qu-LoRA's performance, with sigmoid demonstrating clear superiority across all metrics. Tanh, despite its superficial similarity to sigmoid, exhibits notably worse performance due to its symmetric output range that permits negative values. These negative coherence values can inadvertently suppress task contributions when the system requires positive reinforcement, disrupting the phase-controlled interaction patterns. Softplus introduces instability through its unbounded upper range, allowing excessive coherence that overwhelms the careful balance between tasks in superposition. The lack of upper bound means certain tasks can dominate the system, preventing effective knowledge sharing.
The ReLU-based variant suffers from its piecewise linear nature and non-differentiability at zero, creating optimization challenges during the critical early stages of task learning when coherence parameters hover near initialization values. Interestingly, a learned constant outperforms several dynamic alternatives, revealing that stable, consistent coherence across tasks can be more effective than poorly-regulated variation. This suggests that the mere presence of task-specific adaptation is insufficient; the quality of that adaptation matters more. The complete absence of coherence gating yields the worst results, with catastrophic forgetting nearly quadrupling compared to sigmoid, indicating that coherence modulation is not merely beneficial but essential for amplitude-level interaction stability.

\subsubsection{Phase initialization Analysis}

The phase initialization strategy substantially affects Qu-LoRA's ability to leverage phase-controlled interference for CL, as shown in Tab.~\ref{tab:phase_initialization}. Random phase assignment performs worst among all methods, yielding significantly higher forgetting and lower accuracy. This poor performance stems from the unpredictable interference patterns created when phases bear no relationship to task similarities - related tasks may destructively interfere while unrelated tasks might constructively combine, creating chaotic gradient flows. Uniform spacing shows marginal improvement by ensuring equal phase separation, but this geometric arrangement ignores the semantic relationships between tasks.

Surprisingly, setting all phases to zero (eliminating interference) outperforms random initialization, demonstrating that no interference is preferable to incorrect interference. This baseline essentially reduces to classical superposition without the phase-controlled interference mechanism. Binary phase assignment, which assigns either 0 or $\pi$ based on a simple entanglement threshold, shows substantial improvement by capturing the basic principle of constructive versus destructive interference. The linear mapping based on average entanglement further refines this by providing continuous phase values that reflect the degree of task relationships.
However, all simplified schemes fall short of the optimization-based approach, which achieves superior performance by solving for phases that satisfy all pairwise task relationships simultaneously. The optimization considers the global structure of task interactions rather than local heuristics, finding phase configurations that maximize beneficial knowledge transfer while minimizing harmful interference. The large reduction in forgetting from random initialization to optimized phases underscores that proper phase assignment is not merely an implementation detail but a fundamental component of the quantum-inspired framework.

\subsubsection{Method Comparison Summary}

We compare Qu-LoRA against representative methods from four major CL paradigms. The baseline \textbf{Fine-tune} approach directly updates all parameters without any forgetting prevention mechanism, serving as a lower bound for performance.

\textbf{Regularization-based methods.}  
\textbf{EWC}~\citep{kirkpatrick2017overcoming} applies a Fisher-information-weighted quadratic penalty to constrain updates to parameters deemed critical by previous tasks.  
\textbf{SI}~\citep{zenke2017continual} continuously accumulates a parameter importance score based on the magnitude and sensitivity of past loss changes and penalizes deviations proportionally.

\textbf{Prompt-based methods.}
\textbf{L2P}~\citep{wang2022learning} maintains a dynamically learned prompt pool and retrieves instance-level prompts via similarity to frozen backbone features.  
\textbf{DualPrompt}~\citep{wang2022dualprompt} introduces complementary “general” and “expert” prompt streams to decouple task-invariant and task-specific instructions.  
\textbf{S-Prompt}~\citep{sprompt} constructs domain-aware prompt subspaces guided by CLIP-based semantic indexing.  
\textbf{CODA-Prompt}~\citep{smith2023coda} decomposes learned prompts into orthogonal attention components and composes them dynamically for each input.  
\textbf{HiDe-Prompt~}\citep{wang2024hierarchical} implements a hierarchical prompt architecture that separately encodes shared cluster-level and granular instance-level signals.

\textbf{Adapter-based methods.}
\textbf{Fine-tune Adapter}~\citep{adapter} introduces small task-specific adapters into each layer and fine-tunes only them over a frozen backbone.  
\textbf{Adapt And Merge (ADAM)}~\citep{adamadapter} adapts on the first task using adapters and merges adapted and pre-trained feature spaces for stable downstream task performance.  
\textbf{SEMA}~\citep{SEMA} monitors for layer-wise distribution shifts and selectively self-expands or reuses adapter modules via a learned routing mechanism.  
\textbf{EASE}~\citep{zhou2024expandable} trains a distinct adapter per task and synthesizes features for old-class prototypes using semantic projection without storing exemplars.

\textbf{LoRA-based methods.}
\textbf{InfLoRA}~\citep{liang2024inflora} injects low-rank matrices constrained to lie in subspaces orthogonal to all previous gradients, eliminating interference.  
\textbf{SD-LoRA}~\citep{wu2025s} separates the learning of LoRA magnitude and direction with task-incremental branches whose directions are frozen post-training.  
\textbf{C-LoRA}~\citep{clora} employs a learnable routing matrix to reuse shared low-rank subspaces across tasks while enforcing orthogonality.  
\textbf{CL-LoRA}~\citep{cllora} maintains a shared adapter to capture cross-task information and frozen task-specific branches, using distillation and gradient reallocation to preserve old representations.

In contrast, our \textbf{Qu-LoRA} keeps previous LoRA adapters trainable under coherence-bounded cross-task updates. This design allows related adapters to remain adaptable while maintaining stability through phase-controlled interference patterns.

\subsection{Limitations and Future Work}
\label{sec:limitations}

Qu-LoRA is a classical neural-network method that uses quantum-probability terminology as an operational modeling language. Its additional cost comes from keeping an active adapter bank and estimating pairwise task coherence. In the evaluated 10--40 task regimes, this overhead is modest, but scaling to hundreds of tasks may require sparse adapter activation, task clustering, or low-rank approximations to the coherence matrix.

A second limitation is that task coherence is estimated from frozen-backbone feature statistics. This provides a stable and efficient signal, but it may be less reliable when the frozen representation poorly captures task-relatedness. Future work could explore learned coherence estimators, uncertainty-aware coupling, and adaptive sparsification.

Finally, our evaluation focuses on vision continual learning with pretrained ViT backbones. Extending controlled non-frozen adapter learning to language, multimodal, and domain-incremental medical imaging settings remains an important direction.


\begin{table}[!t]
 \centering
 \caption{Computational cost of enabling backward transfer.}
 \label{tab:cost}
 \begin{tabular}{lcc}
 \toprule
 Method & \textbf{SD-LoRA} & \textbf{Qu-LoRA (Ours)} \\
 \midrule
 Adapters Frozen & Yes & \textbf{No} \\
 GFLOPs & 35.12 & 38.20 (+8.8\%) \\
 Learnable Params/Task & 0.37M & 0.59M \\
 Backward Transfer & \xmark & \cmark \\
 \bottomrule
 \end{tabular}
 \end{table}


\end{document}